\pdfoutput=1
\documentclass[10pt]{article}
\usepackage[margin=1in]{geometry}
\usepackage[T1]{fontenc}
\usepackage{lmodern}
\usepackage{microtype}
\usepackage{amsmath,amssymb}
\usepackage{graphicx}
\usepackage{booktabs}
\usepackage{multirow}
\usepackage{xcolor}
\usepackage[numbers,sort&compress]{natbib}
\usepackage{tikz}
\usetikzlibrary{arrows.meta,positioning,fit,calc,patterns,decorations.pathreplacing}
\definecolor{cU}{HTML}{FFFFFF}
\definecolor{cR}{HTML}{C41E3A}
\definecolor{cF}{HTML}{009E60}
\definecolor{cD}{HTML}{FFD500}
\definecolor{cL}{HTML}{FF7F1F}
\definecolor{cB}{HTML}{0051BA}
\definecolor{cBody}{HTML}{1C1C1C}

\newcommand{\cubeSolved}{%
\fill[cBody, rounded corners=0.9pt] (0.000,4.500) -- (2.598,3.000) -- (2.598,0.000) -- (0.000,1.500) -- cycle;
\fill[cF!86!black, rounded corners=0.55pt] (0.061,4.395) -- (0.805,3.965) -- (0.805,3.105) -- (0.061,3.535) -- cycle;
\fill[cF!86!black, rounded corners=0.55pt] (0.927,3.895) -- (1.671,3.465) -- (1.671,2.605) -- (0.927,3.035) -- cycle;
\fill[cF!86!black, rounded corners=0.55pt] (1.793,3.395) -- (2.537,2.965) -- (2.537,2.105) -- (1.793,2.535) -- cycle;
\fill[cF!86!black, rounded corners=0.55pt] (0.061,3.395) -- (0.805,2.965) -- (0.805,2.105) -- (0.061,2.535) -- cycle;
\fill[cF!86!black, rounded corners=0.55pt] (0.927,2.895) -- (1.671,2.465) -- (1.671,1.605) -- (0.927,2.035) -- cycle;
\fill[cF!86!black, rounded corners=0.55pt] (1.793,2.395) -- (2.537,1.965) -- (2.537,1.105) -- (1.793,1.535) -- cycle;
\fill[cF!86!black, rounded corners=0.55pt] (0.061,2.395) -- (0.805,1.965) -- (0.805,1.105) -- (0.061,1.535) -- cycle;
\fill[cF!86!black, rounded corners=0.55pt] (0.927,1.895) -- (1.671,1.465) -- (1.671,0.605) -- (0.927,1.035) -- cycle;
\fill[cF!86!black, rounded corners=0.55pt] (1.793,1.395) -- (2.537,0.965) -- (2.537,0.105) -- (1.793,0.535) -- cycle;
\fill[cBody, rounded corners=0.9pt] (2.598,3.000) -- (5.196,4.500) -- (5.196,1.500) -- (2.598,0.000) -- cycle;
\fill[cR!68!black, rounded corners=0.55pt] (2.659,2.965) -- (3.403,3.395) -- (3.403,2.535) -- (2.659,2.105) -- cycle;
\fill[cR!68!black, rounded corners=0.55pt] (3.525,3.465) -- (4.270,3.895) -- (4.270,3.035) -- (3.525,2.605) -- cycle;
\fill[cR!68!black, rounded corners=0.55pt] (4.391,3.965) -- (5.136,4.395) -- (5.136,3.535) -- (4.391,3.105) -- cycle;
\fill[cR!68!black, rounded corners=0.55pt] (2.659,1.965) -- (3.403,2.395) -- (3.403,1.535) -- (2.659,1.105) -- cycle;
\fill[cR!68!black, rounded corners=0.55pt] (3.525,2.465) -- (4.270,2.895) -- (4.270,2.035) -- (3.525,1.605) -- cycle;
\fill[cR!68!black, rounded corners=0.55pt] (4.391,2.965) -- (5.136,3.395) -- (5.136,2.535) -- (4.391,2.105) -- cycle;
\fill[cR!68!black, rounded corners=0.55pt] (2.659,0.965) -- (3.403,1.395) -- (3.403,0.535) -- (2.659,0.105) -- cycle;
\fill[cR!68!black, rounded corners=0.55pt] (3.525,1.465) -- (4.270,1.895) -- (4.270,1.035) -- (3.525,0.605) -- cycle;
\fill[cR!68!black, rounded corners=0.55pt] (4.391,1.965) -- (5.136,2.395) -- (5.136,1.535) -- (4.391,1.105) -- cycle;
\fill[cBody, rounded corners=0.9pt] (2.598,6.000) -- (5.196,4.500) -- (2.598,3.000) -- (0.000,4.500) -- cycle;
\fill[cU!100!black, rounded corners=0.55pt] (2.598,5.930) -- (3.343,5.500) -- (2.598,5.070) -- (1.853,5.500) -- cycle;
\fill[cU!100!black, rounded corners=0.55pt] (3.464,5.430) -- (4.209,5.000) -- (3.464,4.570) -- (2.719,5.000) -- cycle;
\fill[cU!100!black, rounded corners=0.55pt] (4.330,4.930) -- (5.075,4.500) -- (4.330,4.070) -- (3.585,4.500) -- cycle;
\fill[cU!100!black, rounded corners=0.55pt] (1.732,5.430) -- (2.477,5.000) -- (1.732,4.570) -- (0.987,5.000) -- cycle;
\fill[cU!100!black, rounded corners=0.55pt] (2.598,4.930) -- (3.343,4.500) -- (2.598,4.070) -- (1.853,4.500) -- cycle;
\fill[cU!100!black, rounded corners=0.55pt] (3.464,4.430) -- (4.209,4.000) -- (3.464,3.570) -- (2.719,4.000) -- cycle;
\fill[cU!100!black, rounded corners=0.55pt] (0.866,4.930) -- (1.611,4.500) -- (0.866,4.070) -- (0.121,4.500) -- cycle;
\fill[cU!100!black, rounded corners=0.55pt] (1.732,4.430) -- (2.477,4.000) -- (1.732,3.570) -- (0.987,4.000) -- cycle;
\fill[cU!100!black, rounded corners=0.55pt] (2.598,3.930) -- (3.343,3.500) -- (2.598,3.070) -- (1.853,3.500) -- cycle;
\draw[cBody, line width=0.7pt, line join=round] (0.000,1.500) -- (2.598,0.000) -- (5.196,1.500) -- (5.196,4.500) -- (2.598,6.000) -- (0.000,4.500) -- cycle;
}

\newcommand{\cubeC}{%
\fill[cBody, rounded corners=0.9pt] (0.000,4.500) -- (2.598,3.000) -- (2.598,0.000) -- (0.000,1.500) -- cycle;
\fill[cR!86!black, rounded corners=0.55pt] (0.061,4.395) -- (0.805,3.965) -- (0.805,3.105) -- (0.061,3.535) -- cycle;
\fill[cD!86!black, rounded corners=0.55pt] (0.927,3.895) -- (1.671,3.465) -- (1.671,2.605) -- (0.927,3.035) -- cycle;
\fill[cD!86!black, rounded corners=0.55pt] (1.793,3.395) -- (2.537,2.965) -- (2.537,2.105) -- (1.793,2.535) -- cycle;
\fill[cR!86!black, rounded corners=0.55pt] (0.061,3.395) -- (0.805,2.965) -- (0.805,2.105) -- (0.061,2.535) -- cycle;
\fill[cF!86!black, rounded corners=0.55pt] (0.927,2.895) -- (1.671,2.465) -- (1.671,1.605) -- (0.927,2.035) -- cycle;
\fill[cF!86!black, rounded corners=0.55pt] (1.793,2.395) -- (2.537,1.965) -- (2.537,1.105) -- (1.793,1.535) -- cycle;
\fill[cR!86!black, rounded corners=0.55pt] (0.061,2.395) -- (0.805,1.965) -- (0.805,1.105) -- (0.061,1.535) -- cycle;
\fill[cF!86!black, rounded corners=0.55pt] (0.927,1.895) -- (1.671,1.465) -- (1.671,0.605) -- (0.927,1.035) -- cycle;
\fill[cF!86!black, rounded corners=0.55pt] (1.793,1.395) -- (2.537,0.965) -- (2.537,0.105) -- (1.793,0.535) -- cycle;
\fill[cBody, rounded corners=0.9pt] (2.598,3.000) -- (5.196,4.500) -- (5.196,1.500) -- (2.598,0.000) -- cycle;
\fill[cB!68!black, rounded corners=0.55pt] (2.659,2.965) -- (3.403,3.395) -- (3.403,2.535) -- (2.659,2.105) -- cycle;
\fill[cB!68!black, rounded corners=0.55pt] (3.525,3.465) -- (4.270,3.895) -- (4.270,3.035) -- (3.525,2.605) -- cycle;
\fill[cB!68!black, rounded corners=0.55pt] (4.391,3.965) -- (5.136,4.395) -- (5.136,3.535) -- (4.391,3.105) -- cycle;
\fill[cD!68!black, rounded corners=0.55pt] (2.659,1.965) -- (3.403,2.395) -- (3.403,1.535) -- (2.659,1.105) -- cycle;
\fill[cR!68!black, rounded corners=0.55pt] (3.525,2.465) -- (4.270,2.895) -- (4.270,2.035) -- (3.525,1.605) -- cycle;
\fill[cR!68!black, rounded corners=0.55pt] (4.391,2.965) -- (5.136,3.395) -- (5.136,2.535) -- (4.391,2.105) -- cycle;
\fill[cD!68!black, rounded corners=0.55pt] (2.659,0.965) -- (3.403,1.395) -- (3.403,0.535) -- (2.659,0.105) -- cycle;
\fill[cR!68!black, rounded corners=0.55pt] (3.525,1.465) -- (4.270,1.895) -- (4.270,1.035) -- (3.525,0.605) -- cycle;
\fill[cR!68!black, rounded corners=0.55pt] (4.391,1.965) -- (5.136,2.395) -- (5.136,1.535) -- (4.391,1.105) -- cycle;
\fill[cBody, rounded corners=0.9pt] (2.598,6.000) -- (5.196,4.500) -- (2.598,3.000) -- (0.000,4.500) -- cycle;
\fill[cU!100!black, rounded corners=0.55pt] (2.598,5.930) -- (3.343,5.500) -- (2.598,5.070) -- (1.853,5.500) -- cycle;
\fill[cU!100!black, rounded corners=0.55pt] (3.464,5.430) -- (4.209,5.000) -- (3.464,4.570) -- (2.719,5.000) -- cycle;
\fill[cU!100!black, rounded corners=0.55pt] (4.330,4.930) -- (5.075,4.500) -- (4.330,4.070) -- (3.585,4.500) -- cycle;
\fill[cU!100!black, rounded corners=0.55pt] (1.732,5.430) -- (2.477,5.000) -- (1.732,4.570) -- (0.987,5.000) -- cycle;
\fill[cU!100!black, rounded corners=0.55pt] (2.598,4.930) -- (3.343,4.500) -- (2.598,4.070) -- (1.853,4.500) -- cycle;
\fill[cU!100!black, rounded corners=0.55pt] (3.464,4.430) -- (4.209,4.000) -- (3.464,3.570) -- (2.719,4.000) -- cycle;
\fill[cU!100!black, rounded corners=0.55pt] (0.866,4.930) -- (1.611,4.500) -- (0.866,4.070) -- (0.121,4.500) -- cycle;
\fill[cR!100!black, rounded corners=0.55pt] (1.732,4.430) -- (2.477,4.000) -- (1.732,3.570) -- (0.987,4.000) -- cycle;
\fill[cR!100!black, rounded corners=0.55pt] (2.598,3.930) -- (3.343,3.500) -- (2.598,3.070) -- (1.853,3.500) -- cycle;
\draw[cBody, line width=0.7pt, line join=round] (0.000,1.500) -- (2.598,0.000) -- (5.196,1.500) -- (5.196,4.500) -- (2.598,6.000) -- (0.000,4.500) -- cycle;
}
\newcommand{\cubeInv}{%
\fill[cBody, rounded corners=0.9pt] (0.000,4.500) -- (2.598,3.000) -- (2.598,0.000) -- (0.000,1.500) -- cycle;
\fill[cL!86!black, rounded corners=0.55pt] (0.061,4.395) -- (0.805,3.965) -- (0.805,3.105) -- (0.061,3.535) -- cycle;
\fill[cL!86!black, rounded corners=0.55pt] (0.927,3.895) -- (1.671,3.465) -- (1.671,2.605) -- (0.927,3.035) -- cycle;
\fill[cL!86!black, rounded corners=0.55pt] (1.793,3.395) -- (2.537,2.965) -- (2.537,2.105) -- (1.793,2.535) -- cycle;
\fill[cF!86!black, rounded corners=0.55pt] (0.061,3.395) -- (0.805,2.965) -- (0.805,2.105) -- (0.061,2.535) -- cycle;
\fill[cF!86!black, rounded corners=0.55pt] (0.927,2.895) -- (1.671,2.465) -- (1.671,1.605) -- (0.927,2.035) -- cycle;
\fill[cL!86!black, rounded corners=0.55pt] (1.793,2.395) -- (2.537,1.965) -- (2.537,1.105) -- (1.793,1.535) -- cycle;
\fill[cF!86!black, rounded corners=0.55pt] (0.061,2.395) -- (0.805,1.965) -- (0.805,1.105) -- (0.061,1.535) -- cycle;
\fill[cF!86!black, rounded corners=0.55pt] (0.927,1.895) -- (1.671,1.465) -- (1.671,0.605) -- (0.927,1.035) -- cycle;
\fill[cL!86!black, rounded corners=0.55pt] (1.793,1.395) -- (2.537,0.965) -- (2.537,0.105) -- (1.793,0.535) -- cycle;
\fill[cBody, rounded corners=0.9pt] (2.598,3.000) -- (5.196,4.500) -- (5.196,1.500) -- (2.598,0.000) -- cycle;
\fill[cF!68!black, rounded corners=0.55pt] (2.659,2.965) -- (3.403,3.395) -- (3.403,2.535) -- (2.659,2.105) -- cycle;
\fill[cR!68!black, rounded corners=0.55pt] (3.525,3.465) -- (4.270,3.895) -- (4.270,3.035) -- (3.525,2.605) -- cycle;
\fill[cR!68!black, rounded corners=0.55pt] (4.391,3.965) -- (5.136,4.395) -- (5.136,3.535) -- (4.391,3.105) -- cycle;
\fill[cF!68!black, rounded corners=0.55pt] (2.659,1.965) -- (3.403,2.395) -- (3.403,1.535) -- (2.659,1.105) -- cycle;
\fill[cR!68!black, rounded corners=0.55pt] (3.525,2.465) -- (4.270,2.895) -- (4.270,2.035) -- (3.525,1.605) -- cycle;
\fill[cR!68!black, rounded corners=0.55pt] (4.391,2.965) -- (5.136,3.395) -- (5.136,2.535) -- (4.391,2.105) -- cycle;
\fill[cF!68!black, rounded corners=0.55pt] (2.659,0.965) -- (3.403,1.395) -- (3.403,0.535) -- (2.659,0.105) -- cycle;
\fill[cU!68!black, rounded corners=0.55pt] (3.525,1.465) -- (4.270,1.895) -- (4.270,1.035) -- (3.525,0.605) -- cycle;
\fill[cU!68!black, rounded corners=0.55pt] (4.391,1.965) -- (5.136,2.395) -- (5.136,1.535) -- (4.391,1.105) -- cycle;
\fill[cBody, rounded corners=0.9pt] (2.598,6.000) -- (5.196,4.500) -- (2.598,3.000) -- (0.000,4.500) -- cycle;
\fill[cU!100!black, rounded corners=0.55pt] (2.598,5.930) -- (3.343,5.500) -- (2.598,5.070) -- (1.853,5.500) -- cycle;
\fill[cU!100!black, rounded corners=0.55pt] (3.464,5.430) -- (4.209,5.000) -- (3.464,4.570) -- (2.719,5.000) -- cycle;
\fill[cB!100!black, rounded corners=0.55pt] (4.330,4.930) -- (5.075,4.500) -- (4.330,4.070) -- (3.585,4.500) -- cycle;
\fill[cU!100!black, rounded corners=0.55pt] (1.732,5.430) -- (2.477,5.000) -- (1.732,4.570) -- (0.987,5.000) -- cycle;
\fill[cU!100!black, rounded corners=0.55pt] (2.598,4.930) -- (3.343,4.500) -- (2.598,4.070) -- (1.853,4.500) -- cycle;
\fill[cB!100!black, rounded corners=0.55pt] (3.464,4.430) -- (4.209,4.000) -- (3.464,3.570) -- (2.719,4.000) -- cycle;
\fill[cU!100!black, rounded corners=0.55pt] (0.866,4.930) -- (1.611,4.500) -- (0.866,4.070) -- (0.121,4.500) -- cycle;
\fill[cU!100!black, rounded corners=0.55pt] (1.732,4.430) -- (2.477,4.000) -- (1.732,3.570) -- (0.987,4.000) -- cycle;
\fill[cU!100!black, rounded corners=0.55pt] (2.598,3.930) -- (3.343,3.500) -- (2.598,3.070) -- (1.853,3.500) -- cycle;
\draw[cBody, line width=0.7pt, line join=round] (0.000,1.500) -- (2.598,0.000) -- (5.196,1.500) -- (5.196,4.500) -- (2.598,6.000) -- (0.000,4.500) -- cycle;
}
\usepackage{caption}
\usepackage{float}
\usepackage{enumitem}
\usepackage[colorlinks=true,linkcolor=blue!50!black,citecolor=blue!50!black,urlcolor=blue!50!black]{hyperref}

\setlist{nosep,leftmargin=*}



\newcommand{\W}{W}
\newcommand{\Vh}{V_\theta}
\newcommand{\pih}{\pi_\theta}
\newcommand{\dist}{d^\star}

\usepackage{xspace}

\title{FrugalCube: Compute-Efficient Learned Search\\from the Rubik's Cube to CNOT Synthesis}
\author{Romain Goldenchtein\\
Universit\'e de Technologie de Troyes\\
\texttt{r.goldenchtein@proton.me}}
\date{}

\begin{document}
\maketitle

\begin{abstract}
Existing learned solvers for the Rubik's cube often require about ten seconds or more per cube to find optimal
solutions for most random scrambles.
This work introduces FrugalCube, a compute-efficient deep learning method for solving the Rubik's cube.
We demonstrate that a 3.9-million-parameter network trained using self-supervised learning on random scrambles from the
goal can guide a wide beam with one network evaluation per expanded state.
The beam also stops at an exact table of the states within eight moves of the goal.
When tested on the 1000 cubes of the DeepCubeA benchmark, FrugalCube found optimal solutions for 84.1\,\% of the cubes
in an average of 0.89\,s per cube on one GPU, and for 92.5\,\% in 4.5\,s.
On 200 of these cubes, FrugalCube found more optimal solutions than the state-of-the-art method CayleyPy,
whose released network was run on the same GPU (84.5 against 77.5\,\%), in about one eighteenth of the time.
Using the same method, FrugalCube synthesized circuits with fewer CNOT gates than IBM's reinforcement-learning models
and AlphaCNOT at comparable runtimes, starting at about one third of a second per circuit on a single CPU core.
Furthermore, we analyze performance by exact distance to the goal, which suggests why increasing beam width helps more
than increasing model size or training time.
\end{abstract}
\section{Introduction}
\label{sec:intro}

The Rubik's cube is a standard benchmark for learned heuristic search.
It has $4.3\times10^{19}$ states, and the goal is to turn its faces until it reaches the solved state.
In the quarter-turn metric (QTM), where a move turns one face by a quarter turn, any scrambled cube is proven to be
solvable in at most 26 moves~\citep{rokicki2014qtm}.
A random state lies about 21 moves from the goal~\citep{rokicki2014qtm}.
Most of the recent learned solvers find their solutions with a beam search.
Starting from the scrambled cube, the beam expands every kept state into its 12 children at each level.
It then scores them with a neural network, and keeps only the best $\W$ (the width of the beam).
A dropped state is never seen again, so the quality of a solver depends on how many states the beam keeps and how well
the network ranks them.

So far, with a single network, the optimal rate went from 60\,\% for DeepCubeA to 70\,\% for EfficientCube and 75\,\%
for CayleyPy, the last two at a beam width of $2^{18}$, and CayleyPy reached 97\,\% at
$2^{24}$~\citep{agostinelli2019deepcubea,takano2023efficientcube,cayleypy2025}.
The authors of CayleyPy found width to be their most important parameter.
But width costs time, and these solvers take about ten seconds or more per cube to find a solution on a recent GPU.
In comparison, a classical optimal solver needs only 2.2\,s per cube, but with 182\,GB of pattern
databases~\citep{korf1997pdb,agostinelli2019deepcubea}.
Most search problems have no such databases, for example the synthesis of quantum circuits, which we study in the
second part of this paper.

\begin{figure}[t]
\centering
\includegraphics[width=0.68\linewidth]{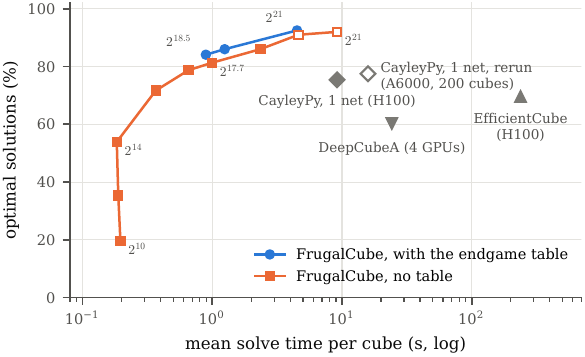}
\caption{Optimal solutions against search time per cube on the 1000 cubes of the DeepCubeA test set, with and without
the endgame table (labels: beam widths; hollow squares: first 300 cubes). Gray:
published results at their reported
times on other hardware; hollow diamond: CayleyPy's released network rerun on the same GPU as FrugalCube. Up to width
$2^{14}$, the time stays near 0.2\,s per cube, a floor set by the fixed cost of each level.}
\label{fig:budget}
\end{figure}

Because most of the progress has come from width, FrugalCube makes each searched state as cheap as possible, so that a
wide beam can fit in one second.
Its network of 3.9M parameters is trained in 100 minutes on random scrambles, without any exact distance or label
taken from search.
The beam scores the twelve children of a state with only one network call.
It explores the cube and its inverse together, and stops as soon as it reaches an exact table of the states within 8
moves of the goal.
With these choices, FrugalCube finds optimal solutions for 84.1\,\% of the DeepCubeA test cubes at a mean of 0.89\,s
per cube on one GPU, and for 92.5\,\% at 4.5\,s (Figure~\ref{fig:budget}).
On the same GPU and on the 200 test cubes where we reran it, CayleyPy's released network needs 15.9\,s per cube for
77.5\,\%, while FrugalCube finds 84.5\,\%.

We also conduct an analysis by exact distance, which suggests why width helps more than a larger network or
longer training.
In its first five levels, the one-second beam keeps every state.
This compensates for the distances where the network's accuracy is at its lowest.
The beam starts to prune 13 to 16 moves from the goal and loses the optimal path 10 to 15 moves from it.
At these distances, the training labels are almost always right, but the network has not learned them reliably.
Our experiments show that the released networks of DeepCubeA, trained on the Bellman targets of reinforcement learning
(RL), and of CayleyPy share this limit.

Compiling a reversible linear function into CNOT gates on a quantum chip is also a shortest-path problem in a group.
IBM's transpiler solves it with policies trained by RL, while AlphaCNOT uses a learned tree
search~\citep{kremer2024rlsynthesis,cossio2026alphacnot}.
Using the same method as for the Rubik's cube, with a network trained for 45 minutes on a laptop CPU, FrugalCube
finds shorter circuits than both, from about a third of a second per circuit on one core.
\section{Related work}
\label{sec:related}

\paragraph{Learned solvers for the Rubik's cube.}
McAleer et al.\ (DeepCube) trained a policy and a value using autodidactic iteration and searched with Monte Carlo
tree search~\citep{mcaleer2019autodidactic}.
They then replaced the tree search with a batch-weighted A* guided by a value learned by approximate value iteration
(DeepCubeA)~\citep{agostinelli2019deepcubea}.
EfficientCube showed that a policy trained to undo the last scramble move is enough to find near-optimal solutions
with a strong beam search~\citep{takano2023efficientcube}.
CayleyPy regressed the scramble length with a value network and scaled the beam to $2^{24}$ states and 26
networks~\citep{cayleypy2025}.
FrugalCube reuses the policy objective of EfficientCube and the value target of CayleyPy.

Q* scores every child of a state from one evaluation of its parent, with a Q-function learned by Q-learning, and was
tested on the cube~\citep{agostinelli2024qstar}.
In FrugalCube, the policy trained on scrambles gives the term that depends on the move.
A Q-head trained on the same scrambles, with the target $k-1$ for the inverse of the last move and $k+1$ for the other
moves, would learn $\Vh(s)+1-2\pih(a|s)$, a function of these two heads, and a Q-head distilled from the network's own
child values brought no gain (Section~\ref{sec:ablation}).
We combine these parts, measure what each is worth at equal search time, and analyse by exact distance
where a learned beam loses the optimal path.

\paragraph{Policies, values and equivalent views in search.}
AlphaZero uses a policy to guide a tree search and a value instead of rollouts~\citep{silver2018alphazero}.
Deferred evaluation gives each child the heuristic value of its parent, which saves one evaluation per child but
leaves the siblings tied~\citep{richter2009deferred,agostinelli2024qstar}.
Dual search exploits the inverse state~\citep{zahavi2006dual}, and perimeter search ends a search in a table of
states near the goal~\citep{dillenburg1994perimeter}.
FrugalCube carries these two ideas into a learned beam.

\paragraph{Learning heuristics by reinforcement.}
Expert iteration~\citep{anthony2017exit}, Bellman targets with limited-horizon search~\citep{hadar2026lhbl},
beam-aware training~\citep{negrinho2018beam} and learning-progress curricula~\citep{matiisen2020tscl} are the training
methods that we compare with self-supervised training at equal training time in Section~\ref{sec:rl}.
\section{FrugalCube}
\label{sec:method}

FrugalCube combines a network trained without distance labels (Section~\ref{sec:training}), a beam search that uses
both of its heads at one network call per expanded state (Section~\ref{sec:search}), and an exact table of the states
near the goal (Section~\ref{sec:table}).
The first two follow one idea, since the cheaper each searched state, the wider the beam that fits in a second.
This idea also sets the size of the network, which is chosen by the quality of the whole solver at the target time per
cube (Section~\ref{sec:ablation}).

\subsection{Problem setting}
\label{sec:setting}

The task is to solve the $3{\times}3{\times}3$ Rubik's cube in the quarter-turn metric.
Every state has 12 neighbours and lies at most 26 moves from the goal~\citep{rokicki2014qtm}.
Since each quarter turn flips the parity of the corner permutation, each move brings the cube exactly one step
closer to the goal or one step further, and never leaves it at the same distance.
In this work, we measure quality on the DeepCubeA test set of 1000 random cubes with known optimal solutions (mean
optimal length 20.64)~\citep{agostinelli2019deepcubea}.
The cost corresponds to the wall-clock search time per cube.

The \emph{scramble length} $k$ is the number of random moves that produced a training state, the \emph{distance}
$\dist(s)$ is the length of a shortest solution of $s$, and the \emph{depth} $t$ of a beam level is the number of
moves the beam has made from its root.
The scramble length differs from the distance because a scramble of length 22 often ends closer than 22 moves from
the goal.

\subsection{Self-supervised training}
\label{sec:training}

\begin{figure}[t]
\centering
\begin{tikzpicture}[font=\small, x=1cm, y=1cm,
  mv/.style={-{Stealth[length=2mm]}, thick, black!75},
  back/.style={-{Stealth[length=2mm]}, thick, orange!85!black, densely dashed},
  lab/.style={font=\footnotesize, align=center, text=black!85}]
\foreach \c/\x in {cubeSolved/0, cubeA/3.2, cubeB/6.4, cubeC/9.6} {
  \begin{scope}[shift={(\x,0)}, scale=0.3] \csname\c\endcsname \end{scope}
}
\foreach \x/\m in {0/R, 3.2/U, 6.4/F$'$} {
  \draw[mv] (\x+1.75,0.9) -- node[above, font=\small\bfseries]{\m} (\x+3.05,0.9);
}
\node[lab, anchor=west] at (11.4,0.9) {$\cdots$\quad up to $k=26$};
\draw[back] (10.4,1.95) to[bend right=30] node[above, lab, text=orange!70!black]{label of $s_3$: F, which undoes F$'$} (7.2,1.95);
\node[lab, anchor=north] at (0.78,-0.12) {$s_0$: solved};
\foreach \x/\k/\a in {3.2/1/R$'$, 6.4/2/U$'$, 9.6/3/F} {
  \node[lab, anchor=north] at (\x+0.78,-0.12) {$s_{\k}$, $k=\k$\\[1pt] policy label: \a\\ value target: \k};
}
\end{tikzpicture}
\caption{Free labels from a random scramble, here R U F$'$. Each prefix of the walk gives a state, a policy label (the
move that undoes the last one) and a value target $k$.}
\label{fig:ssl}
\end{figure}
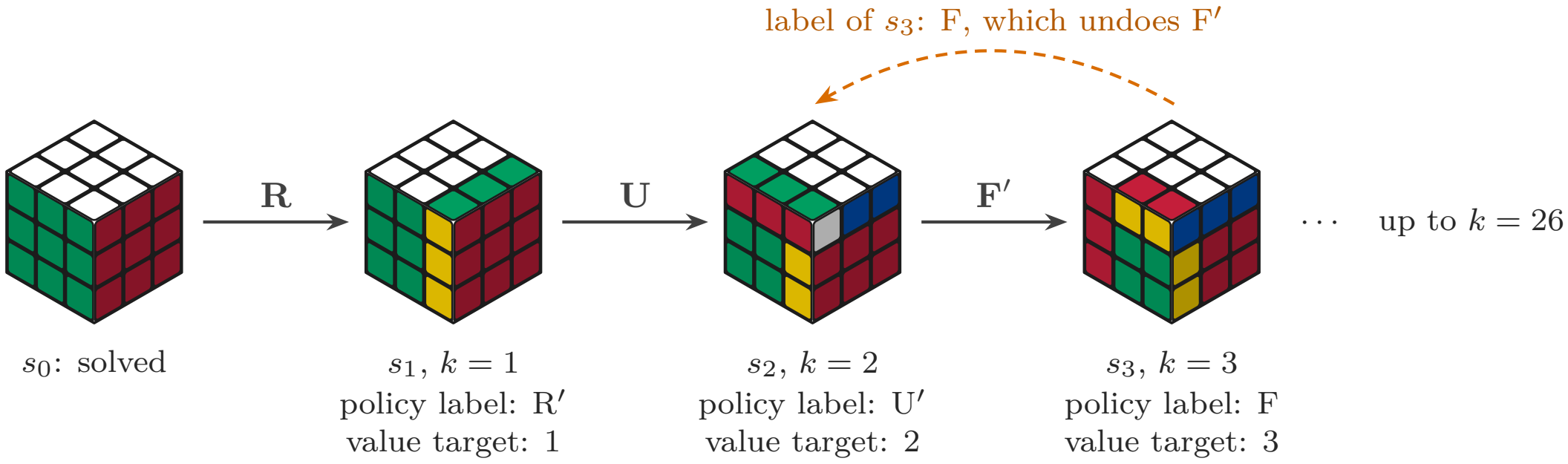

On a random state, the exact distance to the goal is unknown, and learning it by bootstrapped value iteration costs
billions of examples whose targets are themselves network outputs~\citep{agostinelli2019deepcubea}.
On the other hand, a random scramble carries two free labels: the inverse of its last move undoes it, and its length
is an upper bound on the distance to the goal (Figure~\ref{fig:ssl}).

Concretely, each training step draws random walks of 26 quarter turns from the goal.
During a walk, we make sure that no move undoes the previous one and that no move is repeated three times in a row.
After $k$ moves, the state $s_k$ gives one example: the policy label $a_k^{-1}$ (the inverse of the $k$-th move) and
the value target $k$.
The network is a residual MLP~\citep{he2016resnet} with batch normalisation and 3.8M parameters.
It reads the 54 sticker colours as one-hot vectors.
Its policy head is trained by cross-entropy to $a_k^{-1}$ on 8.6 billion examples, in 97 minutes on one GPU.
Because joint training degraded the policy in preliminary runs, we then freeze the trunk and fit a small value head to
$k$ by mean squared error for 3 minutes.
The complete network has 3.9M parameters and is trained in 100 minutes.
Data is generated on the GPU at every step and never stored.

We keep all the prefixes of length 9 to 18, while the shorter and longer ones are only kept with probability 1/4, at
equal batch size.
So the network sees about 1.9 times more examples at these lengths, where it is still learning.
The range follows the measurements of Section~\ref{sec:front}.
It starts at 9 moves, the last length whose labels the network still learns reliably, and stops at 18, before the
scramble length stops tracking the distance (beyond about 20).
We measure what this brings in Section~\ref{sec:ablation}.
The value head is still fitted on uniform prefixes.

Neither head learns the distance itself.
The policy estimates the most likely last move of a scramble ending in a state $s$, whose inverse tends to reduce the
distance to the goal~\citep{takano2023efficientcube}, and the value estimates $\mathbb{E}[k\,|\,s]$, which grows with
$\dist(s)$~\citep{cayleypy2025}.

\subsection{Policy-value beam search from the cube and its inverse}
\label{sec:search}

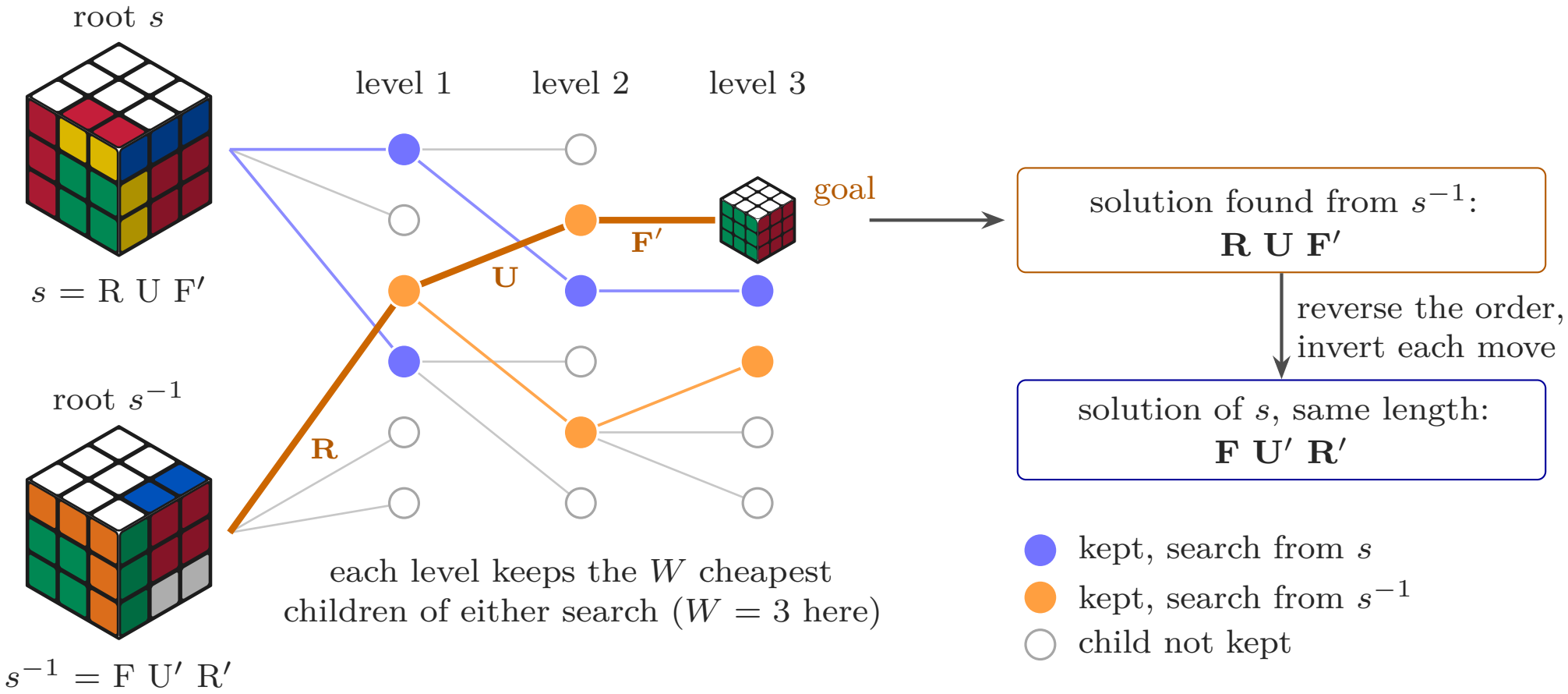
\begin{figure}[t]
\centering
\begin{tikzpicture}[font=\small, x=1cm, y=1cm,
  mv/.style={-{Stealth[length=2mm]}, thick, black!70},
  lab/.style={font=\footnotesize, align=center, text=black!85},
  keptS/.style={circle, fill=blue!55, draw=white, line width=0.6pt, minimum size=2.9mm, inner sep=0pt},
  keptI/.style={circle, fill=orange!75, draw=white, line width=0.6pt, minimum size=2.9mm, inner sep=0pt},
  drop/.style={circle, fill=white, draw=black!35, line width=0.6pt, minimum size=2.5mm, inner sep=0pt},
  eS/.style={blue!45, line width=0.7pt},
  eI/.style={orange!70, line width=0.7pt},
  eD/.style={black!22, line width=0.5pt},
  path/.style={orange!80!black, line width=1.6pt},
  mlab/.style={font=\scriptsize\bfseries, text=orange!70!black, inner sep=1pt}]
\begin{scope}[shift={(0,1.0)}, scale=0.3] \cubeC \end{scope}
\begin{scope}[shift={(0,-2.25)}, scale=0.3] \cubeInv \end{scope}
\node[lab, anchor=south] at (0.78,2.82) {root $s$};
\node[lab, anchor=north] at (0.78,0.95) {$s$ = R U F$'$};
\node[lab, anchor=north] at (0.78,-2.3) {$s^{-1}$ = F U$'$ R$'$};
\node[lab, anchor=south] at (0.78,-0.43) {root $s^{-1}$};
\coordinate (rS) at (1.72,1.9);
\coordinate (rI) at (1.72,-1.35);
\foreach \lev/\x in {1/3.2, 2/4.7, 3/6.2} {
  \node[lab, anchor=south] at (\x,2.25) {level \lev};
}
\foreach \n/\y in {a1/1.9, a2/1.3, a3/0.7, a4/0.1, a5/-0.5, a6/-1.1} { \coordinate (\n) at (3.2,\y); }
\foreach \n/\y in {b1/1.9, b2/1.3, b3/0.7, b4/0.1, b5/-0.5, b6/-1.1} { \coordinate (\n) at (4.7,\y); }
\foreach \n/\y in {c2/1.3, c3/0.7, c4/0.1, c5/-0.5, c6/-1.1} { \coordinate (\n) at (6.2,\y); }
\draw[eD] (rS) -- (a2);  \draw[eD] (rI) -- (a5);  \draw[eD] (rI) -- (a6);
\draw[eD] (a1) -- (b1);  \draw[eD] (a4) -- (b4);  \draw[eD] (a4) -- (b6);
\draw[eD] (b5) -- (c5);  \draw[eD] (b5) -- (c6);
\draw[eS] (rS) -- (a1);  \draw[eS] (rS) -- (a4);
\draw[eS] (a1) -- (b3);  \draw[eI] (a3) -- (b5);
\draw[eS] (b3) -- (c3);  \draw[eI] (b5) -- (c4);
\draw[path] (rI) -- node[mlab, pos=0.42, below right]{R} (a3);
\draw[path] (a3) -- node[mlab, pos=0.45, below right]{U} (b2);
\draw[path] (b2) -- node[mlab, pos=0.5, below]{F$'$} ($(c2)+(-0.36,0)$);
\foreach \n in {a2, a5, a6, b1, b4, b6, c5, c6} { \node[drop] at (\n) {}; }
\foreach \n in {a1, a4, b3, c3} { \node[keptS] at (\n) {}; }
\foreach \n in {a3, b2, b5, c4} { \node[keptI] at (\n) {}; }
\begin{scope}[shift={(5.89,0.94)}, scale=0.12] \cubeSolved \end{scope}
\node[lab, anchor=west, text=orange!70!black] at (6.55,1.55) {goal};
\node[lab, anchor=north, text width=5.2cm] at (4.7,-1.45) {each level keeps the $W$ cheapest children of either search ($W=3$ here)};
\node[keptS] at (8.6,-1.5) {}; \node[lab, anchor=west] at (8.8,-1.5) {kept, search from $s$};
\node[keptI] at (8.6,-1.9) {}; \node[lab, anchor=west] at (8.8,-1.9) {kept, search from $s^{-1}$};
\node[drop] at (8.6,-2.3) {}; \node[lab, anchor=west] at (8.8,-2.3) {child not kept};
\draw[mv] (7.15,1.3) -- (8.3,1.3);
\node[lab, anchor=west, text width=4.2cm, draw=orange!70!black, rounded corners=2pt, inner sep=4pt] (found) at (8.4,1.3)
  {solution found from $s^{-1}$:\\[1pt] \textbf{R U F$'$}};
\node[lab, anchor=north west, text width=4.2cm, draw=blue!60!black, rounded corners=2pt, inner sep=4pt] (sol) at (8.4,-0.05)
  {solution of $s$, same length:\\[1pt] \textbf{F U$'$ R$'$}};
\draw[mv] (found.south) -- node[right, lab, align=left]{reverse the order,\\invert each move} (sol.north);
\end{tikzpicture}
\caption{The cube and its inverse in one beam, on the same scramble. At each level, the beam expands the states it
kept and keeps the $\W$ children of lowest cost, whichever root they come from. Here the search from $s^{-1}$ reaches
the goal in 3 levels, and its solution, reversed with each move inverted, solves $s$ in the same number of moves.}
\label{fig:roots}
\end{figure}

\paragraph{Beam search.}
The beam $B_0$ holds the roots.
At depth $t$, every state of $B_t$ is expanded into its 12 children, and each child receives a cost.
Duplicates and children seen at an earlier depth are pruned, and the $\W$ children with the lowest cost form
$B_{t+1}$.
The search stops at the first depth that contains the goal or a state of the endgame table (with a depth cap of 40).
All states of the same depth are expanded together on the GPU, and an \emph{evaluation} counts one state passed
through the network.

\paragraph{Policy-value score.}
The path cost $-\sum\log\pih$ of EfficientCube needs one evaluation per expanded state but never measures distance,
whereas the child value $\Vh(s\cdot a)$ of DeepCubeA and CayleyPy measures distance at 12 evaluations per expanded
state.
FrugalCube gets distance information for the cost of the policy alone, and scores the child of $s$ by move $a$ with
\begin{equation}
c(s,a) = \Vh(s) - \lambda \log \pih(a\,|\,s), \qquad \lambda = 1,
\label{eq:score}
\end{equation}
from one evaluation of the parent, with no sum over earlier moves.
It is the parent's value that orders the groups of siblings, as in deferred evaluation~\citep{richter2009deferred},
and the policy that orders the siblings within a group, which deferred evaluation leaves tied.
We chose the weight $\lambda=1$ on one half of the test set (Appendix~\ref{app:hyper}).

\paragraph{The cube and its inverse.}
The network is not invariant to the symmetries of the cube, so equivalent versions of a scramble receive partly
independent errors.
FrugalCube therefore searches from $s$ and from its inverse $s^{-1}$.
Both have the same distance to the goal, which dual search exploits in IDA*~\citep{zahavi2006dual}, and a solution
of $s^{-1}$, reversed and inverted, solves $s$ in as many moves.
The two roots share one beam of width $\W$, which costs no more than a search from one root, and each slot goes to
the most promising state of either search (Figure~\ref{fig:roots}).
Unlike a rotation of the whole cube, which leads to the same states relabelled, the inverse leads to different
states and starts a second search (Section~\ref{sec:ablation}).

\subsection{Endgame table}
\label{sec:table}

The 86M states within 8 moves of the goal fit in a table of 775\,MB (their 64-bit hashes, sorted, and their
distances), which the GPU builds in a few seconds by breadth-first search.
As soon as a child of the beam is in the table, the rest of the path is read from it and the search stops.
Stopping at the first hit loses nothing, because a state that enters the table from outside is at distance exactly
8, and any later entry would add the same 8 moves to a longer prefix.
The table thus returns a solution at least as short as the one the beam would have found alone, without searching the
last eight levels.
This is perimeter search~\citep{dillenburg1994perimeter} in a beam.
The search runs on the GPU with one host synchronisation per depth, and Appendix~\ref{app:hyper} gives the
implementation, its memory and all hyperparameters.
\section{Results}
\label{sec:experiments}

\subsection{Setup}
\label{sec:setup}

For all results on the cube, we use the 1000 cubes of the DeepCubeA test set and report the percentage of optimal
solutions ($\uparrow$), the mean solution length ($\downarrow$) and the mean search time per cube, and every search of the main
results solved every cube.
We name two operating points.
The \emph{one-second solver} is FrugalCube with the endgame table at width 360{,}448 ($\approx2^{18.5}$), 0.89\,s per
cube on average.
The \emph{widest solver} is the same search at width $2^{21}$, 4.5\,s per cube.
``No table'' denotes the search without the endgame table, which reaches one second at width 206{,}848
($\approx2^{17.7}$).
We compare two solvers on the same cubes by the mean paired difference of their solution lengths, given in the
tables with its $z$-score (the mean over its standard error).
Since all solutions of a cube have the same parity, a mean difference of $-0.05$ amounts on average to one cube in 40
solved in two fewer moves.
Every result comes from the first training of each network, and Section~\ref{sec:main} gives the spread over three
trainings of the final network.
We checked the design choices made on the test set on fresh random cubes (Appendix~\ref{app:hyper}).
Training and the main searches use one NVIDIA RTX A6000.

\subsection{Main results}
\label{sec:main}

\paragraph{At a mean of 0.89\,s per cube, FrugalCube finds optimal solutions for 84\,\% of the cubes.}
The exact rate is 84.1\,\%, with a 95th percentile of 1.02\,s per cube (Table~\ref{tab:main},
Figure~\ref{fig:budget}).
Without the table, the search finds 81.3\,\% in 0.99\,s.
Two more trainings of this network find 85.2 and 85.0\,\%, which makes the first, used throughout this paper, the
weakest of the three (Table~\ref{tab:seeds}).
From one second to the widest solver, the optimal rate keeps rising, to 92.5\,\% (Appendix~\ref{app:budget}), below
the 97.3 and 98.4\,\% that CayleyPy reports at width $2^{24}$ with one and 26 networks, whose times are not reported.
At width $2^{18}$, the published single-network solvers find fewer optimal solutions, and CayleyPy takes ten times
as long on a faster GPU.
EfficientCube takes 238\,s per cube as measured by CayleyPy~\citep{cayleypy2025}, but this gap is mostly
implementation, since its policy score runs in about one second in FrugalCube's beam (Table~\ref{tab:ablation}).

We also ran CayleyPy's released code and network on the same A6000, on the first 200 test cubes.
They take 15.9\,s per cube at width $2^{18}$ and find 77.5\,\% optimal solutions, where the one-second solver finds
84.5\,\%.
The one-second solver's solutions are 0.13 moves shorter on average, in 18 times less time.
Without the table, FrugalCube returns solutions of the same length as CayleyPy in 16 times less time.
The number of evaluations accounts for most of these ratios.
A value-guided beam evaluates every child, and from its beam sizes CayleyPy's search makes roughly 51M evaluations per
cube, 19 times the 2.7M of the one-second solver.
Per evaluation, the two codes therefore spend about the same time.
Douglas and Fraser-Taliente, whose beam also ends in a ball of states around the goal, report 81.7\,\% optimal
solutions at width $2^{19}$ in 19.9\,s per cube on an RTX 4090.
FrugalCube finds 86.0\,\% at the same width, in 1.25\,s per cube.
On a laptop CPU, FrugalCube finds 35.6\,\% optimal solutions at one second per cube with the table, and
27.7\,\% without it.

\begin{table}[t]
\centering
\caption{Comparison on the DeepCubeA test set (1000 cubes, QTM). Published rows as reported, with their hardware
(n/r: not reported); bold: best learned solver. FrugalCube: first of three trainings (Table~\ref{tab:seeds}).
$^\S$Measured by CayleyPy on an H100. $^\ddagger$Released code and weights, rerun on the same A6000 on the first 200 test cubes. $^\circ$First 300 cubes. Other notes in Appendix~\ref{app:hyper}.}
\label{tab:main}
\small
\resizebox{\linewidth}{!}{%
\begin{tabular}{@{}llllrrr@{}}
\toprule
Method & Params & Training & Search, width & Optimal (\%) $\uparrow$ & Length $\downarrow$ & Time / cube \\
\midrule
Optimal solver (PDBs+)~\citep{agostinelli2019deepcubea} & -- & 182\,GB of pattern databases & IDA* & 100.0 & 20.64 & 2.20\,s \\
\midrule
DeepCubeA~\citep{agostinelli2019deepcubea} & 14.7M & 10B ex. (value iteration), 36\,h, 8 GPUs & weighted A* & 60.3 & 21.50 & 24.2\,s (4 GPUs) \\
EfficientCube~\citep{takano2023efficientcube} & 14.7M & 52B ex., 25.8\,h H100$^\S$ & beam (policy), $2^{18}$ & 69.6 & 21.26 & 238\,s (H100)$^\S$ \\
Douglas \& Fraser-Taliente~\citep{douglas2025ball} & 16M & 100M walks of 30 moves, RTX 4090 & beam (score) + goal ball, $2^{18}$ & 76.6$^\ast$ & 21.11$^\ast$ & 10.1\,s (RTX 4090) \\
CayleyPy~\citep{cayleypy2025}, 1 net & 4M & 8B ex., 3.0\,h H100 & beam (value), $2^{18}$ & 75.4 & 21.14 & 9.16\,s (H100) \\
CayleyPy, 1 net & 4M & 8B ex., 3.0\,h H100 & beam (value), $2^{24}$ & 97.3 & 20.69 & n/r \\
CayleyPy, 26 nets & 26$\times$4M & 26$\times$ the above & beam (value), $2^{24}$ & \textbf{98.4}$^\P$ & \textbf{20.67} & n/r \\
CayleyPy, 1 net, rerun$^\ddagger$ & 4M & released weights & beam (value), $2^{18}$ & 77.5 & 21.09 & 15.9\,s (A6000) \\
\midrule
FrugalCube & 3.9M & 9.1B ex., 1.7\,h A6000 & beam (policy-value) + table, $2^{18.5}$ & 84.1 & 20.96 & \textbf{0.9\,s} \\
FrugalCube & 3.9M & same & $2^{19}$ & 86.0 & 20.92 & 1.2\,s \\
FrugalCube & 3.9M & same & $2^{21}$ & 92.5 & 20.79 & 4.5\,s \\
FrugalCube, no table & 3.9M & same & beam (policy-value), $2^{17.7}$ & 81.3 & 21.02 & 1.0\,s \\
FrugalCube, no table & 3.9M & same & $2^{19}$ & 86.0 & 20.92 & 2.3\,s \\
FrugalCube, no table & 3.9M & same & $2^{21}$ & 92.0$^\circ$ & 20.79$^\circ$ & 9.2\,s \\
\bottomrule
\end{tabular}}
\end{table}

\paragraph{The table saves the last levels of every search.}
At width $2^{19}$, the search with and without the table returns the same length on every test cube, and the table
halves the time, 1.25 against 2.35\,s per cube.
Around one second per cube, the time saved goes into a wider beam, which raises the optimal rate from 81.3 to
84.1\,\%, for 775\,MB of memory.

\subsection{What each part of the solver is worth}
\label{sec:ablation}

\begin{figure}[t]
\centering
\includegraphics[width=\linewidth]{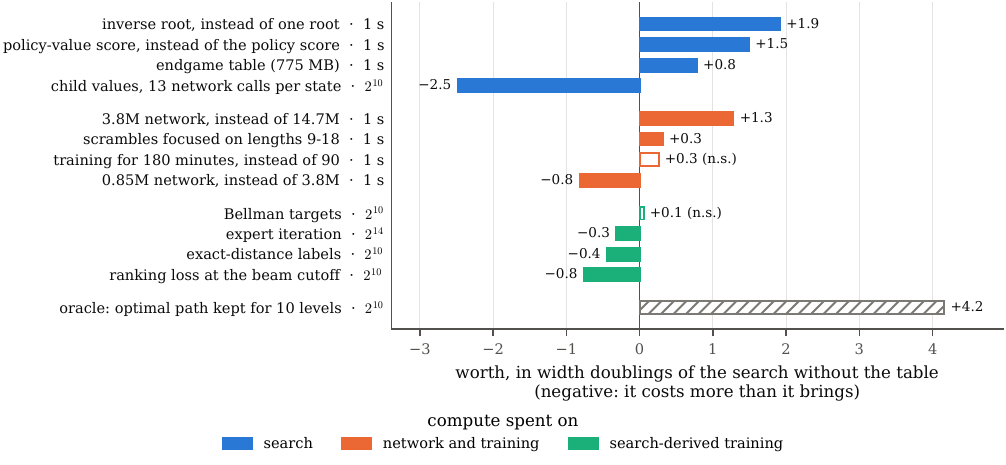}
\caption{What each change is worth, in width doublings of the search without the table, at the operating point given
after its name. Search components and network sizes are compared at equal search time, the child values at equal
evaluations, and training changes at equal examples or at equal training time. Hollow: not significant;
hatched: the oracle of Section~\ref{sec:gateb}, which uses privileged information.}
\label{fig:prices}
\end{figure}

\paragraph{A common unit.}
Since changes are measured at different widths, we convert each of them into width doublings.
This is the number of times the search without the table would have to double its beam to shorten its solutions as
much (Appendix~\ref{app:budget}).
Near one second per cube, a doubling shortens the solutions by about 0.07 moves and roughly doubles the search time.
Below this width, a doubling is worth more moves, with 0.15 from $2^{16}$ to $2^{17}$.
We convert each change on the curve around its own operating point.
So when a part is removed, which lengthens the solutions, it is converted on the narrower side, where a doubling is
worth more moves.
Figure~\ref{fig:prices} gives every change of this paper in this unit.

\begin{table}[t]
\centering
\caption{Ablation of the search with the final network, without the table, on the 1000 test cubes, at width $2^{10}$
(laptop CPU) and at one second per cube (width $2^{17.7}$, A6000). $\Delta$: paired length difference to the default
search ($z$). $^\ast$Over the 717 cubes solved within the depth cap of 40. The child-value score was not run at one
second.}
\label{tab:ablation}
\small
\resizebox{\linewidth}{!}{%
\begin{tabular}{@{}lrrrrr@{}}
\toprule
& \multicolumn{3}{c}{Width $2^{10}$ (CPU)} & \multicolumn{2}{c}{One second per cube (A6000)} \\
\cmidrule(lr){2-4}\cmidrule(l){5-6}
Search & Optimal (\%) $\uparrow$ & $\Delta$ length ($z$) $\downarrow$ & Evaluations & Optimal (\%) $\uparrow$ &
$\Delta$ length ($z$) $\downarrow$ \\
\midrule
policy score (path $-\log\pi$), one root & 10.5 & $+0.702$ ($+13.4$) & 21k & 61.0 & $+0.436$ ($+14.4$) \\
policy score, cube and inverse & 12.8 & $+0.448$ ($+9.8$) & 21k & 73.0 & $+0.178$ ($+7.8$) \\
policy-value score, one root & 15.2 & $+0.206$ ($+5.0$) & 21k & 69.1 & $+0.254$ ($+9.9$) \\
policy-value score, cube and inverse (default) & 19.4 & -- & 21k & 81.3 & -- \\
child-value score, equal width & 20.7 & $+0.138$ ($+2.9$) & 249k & -- & -- \\
child-value score, similar evaluations ($W/13$) & 4.0 & $+6.100$ ($+32.5$)$^\ast$ & 28k & -- & -- \\
\bottomrule
\end{tabular}}
\end{table}

\paragraph{The score and the inverse root each count for more than one doubling.}
At one second per cube and equal evaluations, the policy-value score shortens the solutions by 0.18 moves over the
policy score of EfficientCube.
The inverse root shortens them by 0.25 moves over a single root (Table~\ref{tab:ablation}).
These are 1.5 and 1.9 width doublings, and 2.8 together.
The policy score sums $-\log\pih$ along the path, whereas Eq.~\eqref{eq:score} uses only the last move's, so the two
scores differ in both terms.
We also tried a second root rotated about a main diagonal, with the uniform network (Section~\ref{sec:analysis}).
It brings nothing at width $2^{10}$ and costs 0.2 of a doubling at $2^{12}$, whereas the inverse gains 0.9 at both
widths.
The reason is that the rotated root fills the beam with copies of the first one's states.
Scoring every child by its own value, as DeepCubeA and CayleyPy do, gives slightly longer solutions at equal width for
12 times the evaluations.
With the policy term added, child values gain 1.2 doublings at equal width, but they lose 2.5 at equal evaluations.
Furthermore, a Q-head that predicts them from the parent, as in Q* search, only matches the default score
(Appendix~\ref{app:gates}).

\paragraph{Of the sizes tested, the best network at one second has about 4M parameters.}
A smaller network allows a wider beam in the same time, so the most accurate network need not be the best solver.
Sizes here count the trunk and the policy head.
After 30 minutes of training each, the 3.8M network reaches a beam 2.2 times wider than the 14.7M network of
DeepCubeA and EfficientCube.
Its solutions are 0.23 moves shorter, which is worth 1.3 doublings (Appendix~\ref{app:train}).
It loses little accuracy to the larger network, because at equal training time it processes more examples.
But going smaller stops helping, and the 0.85M network loses 0.8 of a doubling to the 3.8M one.
Its 4.4 times fewer parameters give a beam only 1.8 times wider, because beam bookkeeping comes to dominate, while its
accuracy falls.

\paragraph{Training longer helps only over many cubes.}
Training for 90 minutes instead of 30 gains about two thirds of a width doubling.
Training for 180 minutes instead of 90 gains a further 0.2 to 0.3, but this difference is not significant.
Since training is paid once and search on every cube, the extra 90 minutes would pay off at one second per cube only
after about 30{,}000 cubes.

\paragraph{Focusing the examples gives about a third of a doubling.}
Keeping the lengths 9 to 18 more often (Section~\ref{sec:training}) shortens the solutions at one second by 0.05
moves after 30 minutes of training and by 0.03 after 90 minutes.
These gains are measured on the test cubes and 1000 fresh cubes together, and they are worth 0.33 and 0.32 width
doublings.
Each of three focused networks beats each of three uniform ones (one chance in 20 without an effect;
Table~\ref{tab:seeds}).
Moreover, the focused network of 90 minutes matches a uniform one trained twice as long.
Over these three trainings, on the 1000 test cubes alone, the gain is 0.43 width doublings (Appendix~\ref{app:hyper}),
against 0.32 for the first training on the 2000 cubes above.
Its gain in moves shrinks as a uniform network learns these lengths by itself.
\section{Why width helps}
\label{sec:analysis}

Width keeps helping where a larger network and longer training stop helping (Section~\ref{sec:ablation}).
In this section, we explain why, by following the beam level by level and measuring the network by exact distance to
the goal.
For the measurements, we use the prefixes of the optimal solutions of the 1000 test cubes (about 20{,}600 states, each
with one known optimal move).
We measure the 3.8M network trained for 90 minutes on uniform lengths, which we call the uniform network below, and
whose measurements set the focused lengths of the final network.

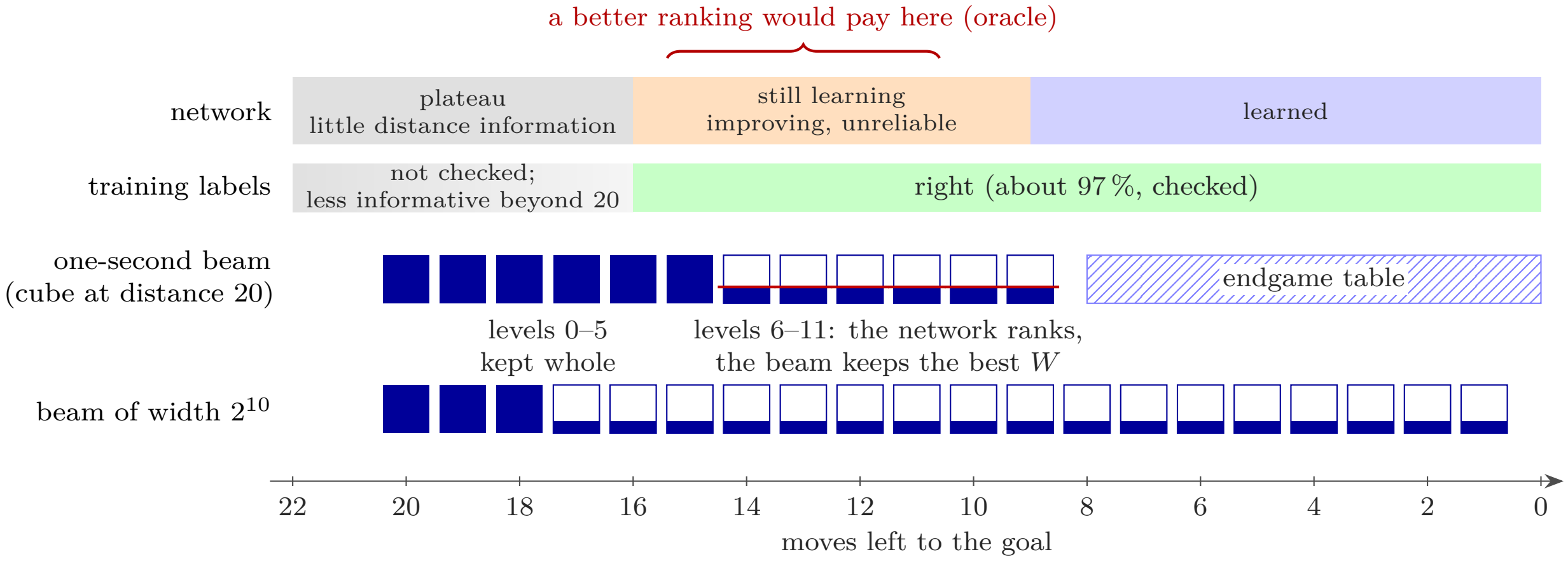
\begin{figure}[t]
\centering
\begin{tikzpicture}[font=\small, x=1cm, y=1cm,
  lab/.style={font=\footnotesize, align=center, text=black!85},
  row/.style={font=\footnotesize, align=right, anchor=east, text width=2.75cm}]
\newcommand{\X}[1]{\fpeval{0.59*(22-(#1))+2.9}}
\node[row] at (2.8,3.3) {network};
\fill[black!12] (\X{22},2.95) rectangle (\X{16},3.65); \node[lab, font=\scriptsize] at ({(\X{22}+\X{16})/2},3.3) {plateau\\little distance information};
\fill[orange!25] (\X{16},2.95) rectangle (\X{9},3.65); \node[lab, font=\scriptsize] at ({(\X{16}+\X{9})/2},3.3) {still learning\\improving, unreliable};
\fill[blue!18] (\X{9},2.95) rectangle (\X{0},3.65); \node[lab, font=\scriptsize] at ({(\X{9}+\X{0})/2},3.3) {learned};
\node[row] at (2.8,2.5) {training labels};
\shade[left color=black!12, right color=black!4] (\X{22},2.25) rectangle (\X{16},2.75);
\fill[green!22] (\X{16},2.25) rectangle (\X{0},2.75);
\node[lab, font=\scriptsize] at ({(\X{22}+\X{16})/2},2.5) {not checked;\\less informative beyond 20};
\node[lab] at ({(\X{16}+\X{0})/2},2.5) {right (about 97\,\%, checked)};
\node[row] at (2.8,1.55) {one-second beam\\(cube at distance 20)};
\foreach \d in {20,19,18,17,16,15} { \fill[blue!60!black] ({\X{\d}-0.24},1.3) rectangle ({\X{\d}+0.24},1.8); }
\foreach \d in {14,13,12,11,10,9} { \fill[blue!60!black] ({\X{\d}-0.24},1.3) rectangle ({\X{\d}+0.24},1.47);
  \draw[blue!60!black] ({\X{\d}-0.24},1.3) rectangle ({\X{\d}+0.24},1.8); \draw[red!75!black, thick] ({\X{\d}-0.3},1.47) -- ({\X{\d}+0.3},1.47); }
\fill[pattern=north east lines, pattern color=blue!50] (\X{8},1.3) rectangle (\X{0},1.8);
\draw[blue!50] (\X{8},1.3) rectangle (\X{0},1.8);
\node[lab, fill=white, inner sep=1pt] at ({(\X{8}+\X{0})/2},1.55) {endgame table};
\node[lab, anchor=north] at ({(\X{20}+\X{15})/2},1.25) {levels 0--5\\kept whole};
\node[lab, anchor=north] at ({(\X{14}+\X{9})/2},1.25) {levels 6--11: the network ranks,\\the beam keeps the best $W$};
\node[row] at (2.8,0.2) {beam of width $2^{10}$};
\foreach \d in {20,19,18} { \fill[blue!60!black] ({\X{\d}-0.24},-0.05) rectangle ({\X{\d}+0.24},0.45); }
\foreach \d in {17,...,1} { \fill[blue!60!black] ({\X{\d}-0.24},-0.05) rectangle ({\X{\d}+0.24},0.07);
  \draw[blue!60!black] ({\X{\d}-0.24},-0.05) rectangle ({\X{\d}+0.24},0.45); }
\draw[decorate, decoration={brace, amplitude=4pt}, thick, red!70!black] (\X{15.4},3.85) -- (\X{10.6},3.85)
  node[midway, above=4pt, lab, text=red!70!black]{a better ranking would pay here (oracle)};
\draw[-{Stealth[length=2mm]}, black!70] (\X{22.4},-0.55) -- (\X{-0.4},-0.55);
\foreach \d in {22,20,...,0} { \draw[black!70] (\X{\d},-0.5) -- (\X{\d},-0.6); \node[lab, anchor=north] at (\X{\d},-0.6) {\d}; }
\node[lab, anchor=north] at ({(\X{22}+\X{0})/2},-0.95) {moves left to the goal};
\end{tikzpicture}
\caption{Where the search depends on the network, by moves left to the goal. Top: how well the uniform network ranks
states, by exact distance, and how good its training labels are, measured by scramble length $k$ and placed at
distance $k$. Scramble length and distance match closely up to 16 moves, where a scramble ends on average at most 0.7
moves short of $k$
(Table~\ref{tab:labels}). Bottom: the levels the beam keeps whole (tall bars) and the levels where it ranks and cuts
(short bars), for a cube at distance 20.}
\label{fig:map}
\end{figure}

\subsection{The beam keeps every state, then chooses}
\label{sec:cut}

A beam keeps every state as long as a level is not full.
Level $t$ thus holds the $2|S_t|$ states at $t$ moves from either root, the cube or its inverse (24 at the first
level, 228 at the second, then about 9.4 times more per level).
A beam of width $\W$ therefore chooses for the first time at the first level where $2|S_t|>\W$.
The number of evaluations measured on every test cube matches this count exactly.
The one-second beam keeps every state for five levels and first chooses at the sixth, 13 to 16 moves from the goal for
cubes at distances 19 to 22, and the widest solver first chooses at the seventh.
Since each further level kept whole costs about 9.4 times the width, this is also where width stops being a cheap
way around the network.
After its first cut, the one-second beam ranks about six more levels before it meets the endgame table
(Figure~\ref{fig:map}).

\subsection{The path is lost just past the cut, and again closer to the goal}
\label{sec:gateb}

\begin{figure}[t]
\centering
\begin{minipage}[c]{0.5\linewidth}
\includegraphics[width=\linewidth]{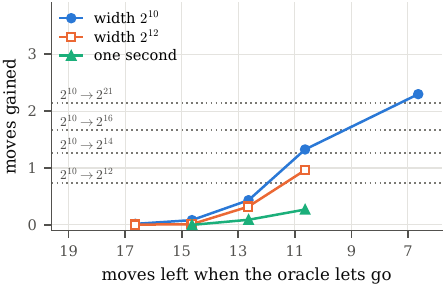}
\end{minipage}\hfill
\begin{minipage}[c]{0.46\linewidth}
\caption{What keeping the optimal path is worth. Moves gained by an oracle that keeps an optimal path in the beam
until the given number of moves from the goal, at widths $2^{10}$ and $2^{12}$ and at one second per cube (dotted:
what widening the beam from $2^{10}$ gains, without the oracle).}
\label{fig:oracle}
\end{minipage}
\end{figure}

On 120 fresh cubes, a beam of width $2^{10}$ drops the solution path found at width $2^{16}$ with the same network on
106 of them.
It drops it early, at the fifth level for the median cube, and narrowly, at a rank of about twice the width.

We use an oracle to measure how much keeping a good path is worth, and down to which distance.
It keeps one optimal path of each test cube in the beam for the first $T$ levels, adding it back whenever the beam
drops it, and then lets the beam continue alone.
At width $2^{10}$, keeping the path until 15 to 17 moves from the goal gains almost nothing
(Figure~\ref{fig:oracle}).
The gain comes closer to the goal: one width doubling when the path is kept until about 13 moves from the goal, and
four when it is kept until about 11.
Width $2^{12}$ behaves alike.
At one second per cube, with the uniform network and without the table, keeping the path until about 11 moves from
the goal raises the optimal rate from 82 to 95\,\% on the first 200 cubes, more than the 91.5\,\% that the widest
solver finds on these cubes in about 4.5 times the time.
Keeping the path through the earliest levels therefore gains little, because the beam drops it again 10 to 15 moves
from the goal, and at one second the first five levels are crossed by enumeration anyway.

\subsection{How well the network ranks at these distances}
\label{sec:front}

\begin{table}[t]
\centering
\caption{The labels of random scrambles, on 400 scrambles drawn as in training, with the exact distance $d$ of every
prefix. Shortest path: the scramble still ends at distance $k$, so the value target is exact. Label right: its last
move took the cube further from the goal, so the policy label brings it closer. Last two columns: the uniform network
ranks the label first; its top move brings the cube closer, whether or not it is the label.}
\label{tab:labels}
\small
\resizebox{\linewidth}{!}{%
\begin{tabular}{@{}rrrrrr@{}}
\toprule
Scramble length $k$ & Shortest path (\%) & Mean $k-d$ & Label right (\%) & Network picks the label (\%) &
Network's move improves (\%) \\
\midrule
4 & 94 & 0.12 & 96 & 82 & 100 \\
8 & 86 & 0.32 & 98 & 89 & 100 \\
10 & 82 & 0.41 & 97 & 76 & 90 \\
12 & 79 & 0.51 & 98 & 61 & 72 \\
14 & 75 & 0.59 & 98 & 43 & 52 \\
16 & 72 & 0.70 & 97 & 36 & 45 \\
\bottomrule
\end{tabular}}
\end{table}

\begin{figure}[t]
\centering
\includegraphics[width=0.8\linewidth]{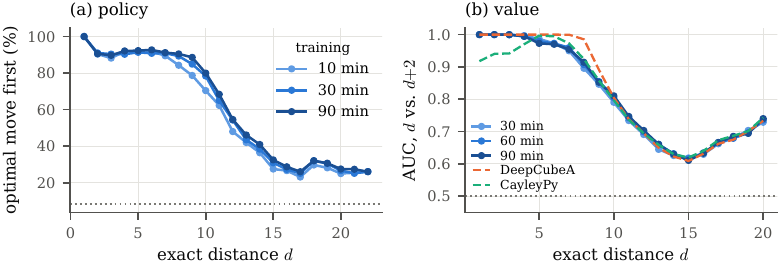}
\caption{How well the uniform network ranks states, by exact distance. (a) Share of states at exact distance $d$ whose known
optimal move the policy ranks first (dotted: chance). (b) Probability that the value ranks a state at distance $d$
below one at $d+2$ (dashed: the released networks of DeepCubeA and CayleyPy).}
\label{fig:knows}
\end{figure}

The labels of random scrambles are almost always right at these distances (Table~\ref{tab:labels}).
A random scramble rarely wanders back towards the goal, because nearly all the moves of a state lead away from it.
At every scramble length from 5 to 16, the last move took the cube further from the goal 96.8 to 98.5\,\% of the
time, so the policy label, its inverse, brings the cube closer.
The value target is exact less often, since the scramble is still a shortest path for 82\,\% of the scrambles of
length 10 and 72\,\% of those of length 16.
Yet the network picks the policy label for 89\,\% of the states at length 8 and only 36\,\% at length 16.
A right label is not always the only right move, since after two moves on opposite faces both inverses bring the
cube closer.
In Table~\ref{tab:labels}, we therefore also count the cases where the network's top move brings the cube closer.
It does so for 98\,\% of the states or more up to length 9, but for 72\,\% at length 12 and 45\,\% at length 16.
Between about 10 and 16 moves, the network thus fails to learn a label that is almost always right.
The limit therefore lies in learning, and from these measurements we cannot tell how much of it comes from the number of
examples and how much from the representation or the optimisation.

From length 12 to 24, the accuracy on the policy label, measured above chance, is multiplied by 0.82 with each move.
The factor is the same after 1.0, 2.9 and 8.6 billion examples, so 8.6 times more examples shift the curve by only
about one move.
Beyond about 20 moves, a second limit appears.
The scramble length then exceeds the distance of most states, and the last move no longer tells where the goal is.

Both heads show this limit by exact distance (Figure~\ref{fig:knows}a,\,b).
The policy ranks a known optimal move first for about 90\,\% of the states up to distance 8.
This share falls to 41\,\% at distance 14, and then stays near 30\,\% from 16 to 22.
It is still more than three times chance, but flat.
This counts one known optimal move per state, a bound that is nearly tight from 16 to 19 moves, where a state has on
average at most 1.2 to 1.3 improving moves, and loose beyond (Appendix~\ref{app:gates}).
The value tells distance $d$ from $d+2$ with an AUC above 0.95 up to $d=7$, of 0.70 at $d=12$, and of 0.61 at $d=15$,
its minimum.
Training for 90 minutes instead of 10 improves the policy at distances 8 to 14 only and leaves the value's minimum
unchanged, a minimum that also appears with the 14.7M network and with a value network trained alone in the style of
CayleyPy.
Two networks trained by others show it too, the released networks of DeepCubeA, trained by approximate value
iteration on Bellman targets, and of CayleyPy (Figure~\ref{fig:knows}b).
A 15.5M policy network, whose input is a piece encoding made canonical under the 48 symmetries of the cube, ranks the
optimal move first for 42\,\% of the states at distance 14 and 29\,\% at 16, like the uniform network.
Beyond about 16 moves, the ranking thus reaches a \emph{plateau} that size, data, symmetry-canonical inputs, value
iteration and the training changes of Section~\ref{sec:rl} did not move, for multilayer perceptrons on these inputs.
For every network, the AUC rises again beyond 15 moves, which we do not explain.

Putting these measurements together, we obtain the picture of Figure~\ref{fig:map}.
The one-second beam crosses most of the plateau by enumeration and ranks from 13 to 16 moves down to about 8 moves
from the goal, where the network improves with training but is not yet reliable, and where the oracle shows the
optimal path is lost.
\section{Changing what the network learns}
\label{sec:rl}

The optimal path is lost 10 to 15 moves from the goal, where the training labels are right but the network has not
learned them reliably.
Better targets, from exact distances, Bellman updates or search, could help there, and so could a better choice of the
self-supervised examples.
We ran each of the pilots below once, starting from the uniform network, most of them on a laptop CPU
(Appendix~\ref{app:rl}).

\paragraph{Better targets improved calibration only.}
Fine-tuning the uniform network on Bellman targets $1+\min_a\Vh(s\cdot a)$, on exact distances or on search labels
improves the calibration of the value, with a squared error at distance 14 that falls from 18.3 to between 2.9 and
8.0.
Yet the AUC between distances 14 and 16 stays within 0.01 of the base network, and none of these targets shortened the
solutions in these pilots (Figure~\ref{fig:prices}).
Training ten times longer on exact distances memorises them, since the AUC on the labelled states rises to 0.97 while
on other cubes it stays at 0.60 to 0.62.
A pairwise loss that asks the network to rank a teacher's path above the other states at the beam cutoff, which is
what a beam needs~\citep{negrinho2018beam}, wins more held-out pairs (77.5 against 74.0\,\%) but gives
longer solutions.
Expert iteration~\citep{anthony2017exit} loses to self-supervised training at equal training time, and a search label
costs about a thousand times as much as a self-supervised example.
In these pilots, the network thus learns how far a state is on average, while a beam needs to know which of two
states is closer.
DeepCubeA's released network, trained on Bellman targets at a much larger scale, shows the same low
AUC (Section~\ref{sec:front}).

\paragraph{A curriculum finds the focused lengths by itself.}
A learning-progress curriculum~\citep{matiisen2020tscl} keeps each scramble length in proportion to how fast the
network's accuracy on it changes (Appendix~\ref{app:curriculum}).
With as many examples as the final network, it favoured the middle lengths from its first decisions, moved
outward as the network progressed, and never favoured the long lengths over them.
In effect, it found the focused lengths of Section~\ref{sec:training} without the analysis.
Its own gain over uniform lengths, 0.13 of a doubling, is not significant (Table~\ref{tab:samples}).
\section{The same solver on CNOT circuit synthesis}
\label{sec:cnot}

\paragraph{The problem.}
Two-qubit operations are typically more error-prone than single-qubit gates, making reductions in entangling-gate
count an important objective in quantum circuit compilation.
Native gate sets and physical error rates depend on the hardware architecture and implementation.
When a circuit on $n$ qubits is made only of CNOT gates, it computes a reversible linear function of their bits,
which an invertible $n\times n$ matrix over $\mathrm{GF}(2)$ describes completely.
The gate $\mathrm{CNOT}(c,t)$ adds row $c$ of this matrix to row $t$.
This operation is allowed in the synthesis problem only between qubits connected in the layout.
Finding a short circuit for a matrix $M$ is therefore a shortest-path problem like the cube.
The state is the matrix, a move is an allowed CNOT and the goal is the identity.
A path from $M$ to the identity, read backwards, is a circuit for $M$, since each CNOT is its own inverse.
IBM's transpiler synthesises this type of circuit with a policy trained by PPO for each layout, sampling rollouts and
keeping the shortest~\citep{kremer2024rlsynthesis}.
AlphaCNOT trains a policy and a value by tree search, in the manner of Gumbel MuZero, and keeps the best of up to 100
searches~\citep{cossio2026alphacnot}.
On the 8-qubit layouts used here, these learned solvers need 39 to 50 CNOT per random matrix, where classical methods
such as RowCol and Steiner-Gauss need 54 to 64, as AlphaCNOT reports on its own instances (references to these methods
in~\citep{cossio2026alphacnot}).

\paragraph{What changes.}
We carry over the labels, the score and the beam, and set the network, its training and $\lambda$ again for the
new problem.
Here the network is a smaller residual MLP of 0.22M parameters, which reads the 64 bits of an 8-qubit matrix and has
two heads, as on the cube.
Both heads are trained together, on every prefix of random walks of 300 CNOTs from the identity, with the same labels
as on the cube but without focused lengths, 94M to 104M examples in 45 minutes on 3 threads of the laptop CPU.
The search is the beam of Section~\ref{sec:search}, from $M$ and $M^{-1}$, with the score of Eq.~\eqref{eq:score}
and an endgame table of the matrices within 7 CNOTs of the identity, or 8 on 8-T1.
Random walks fold back, that is, return towards the identity, far more often than on the cube, and the value is on
another scale.
For a random matrix, solved in about 37 CNOTs, it estimates a scramble length of about 205, and $\lambda$ is
32 or 64 instead of 1, set for each layout on 50 separate random matrices.

\paragraph{Baselines and protocol.}
The four layouts are those of IBM's 8-qubit models that AlphaCNOT also uses, which it calls 8-H, 8-T2, 8-F and 8-T1.
Every method runs on one core of the same laptop, on the same 200 random invertible matrices per layout, and must
reproduce each matrix exactly.
Physical execution fidelity and two-qubit circuit depth are outside the scope of these benchmarks.
IBM's and AlphaCNOT's released models run with their own search, as the best of $k$ rollouts or episodes.
We measure the times with one method running at a time and nothing else on the laptop, on the first 20 of these
matrices (Appendix~\ref{app:cnot}).
We check every circuit, FrugalCube's and IBM's with Qiskit and AlphaCNOT's by replaying it.
On these matrices, AlphaCNOT's best of 100 needs 38.48, 38.84, 42.27 and 44.81 CNOT, close to the 38.70, 39.19, 42.03
and 44.82 it reports on its own instances.

\begin{figure}[!t]
\centering
\includegraphics[width=\linewidth]{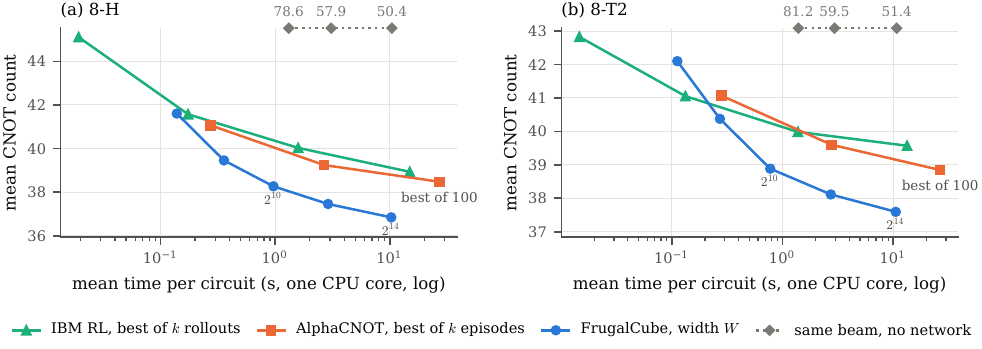}
\caption{Mean CNOT count against mean time per circuit on 8-H and 8-T2, on one CPU core, for the methods of
Table~\ref{tab:cnot}
(labels: FrugalCube's beam widths). Gray: the same beam without network; its points above the plotted range are drawn
on the top edge, with their value.}
\label{fig:cnot}
\end{figure}

\paragraph{Results.}
From about a third of a second per circuit, FrugalCube gives the lowest mean CNOT counts at comparable synthesis times
(Table~\ref{tab:cnot}, Figure~\ref{fig:cnot}).
In under one second, it matches or beats AlphaCNOT's best of 100 searches, which takes about 27\,s, with paired differences
of $-0.21$ CNOT on 8-H and $+0.04$ on 8-T2 (95\,\% confidence intervals $[-0.41, -0.01]$ and $[-0.15, +0.23]$).
At about the time of AlphaCNOT's best of 10, near 2.8\,s, its circuits are 1.8 and 1.5 CNOT shorter
($[-2.03, -1.54]$ and $[-1.70, -1.27]$).
It also beats IBM's best of 10{,}000 rollouts, which takes 13 to 15\,s, by 0.7 CNOT from width 1024.
Below a third of a second, IBM's best of 100 rollouts is as good or better.
On 8-F and 8-T1, FrugalCube gives the shortest circuits from a tenth of a second, and at width 16{,}384 its circuits
are 1.8 and 2.3 CNOT shorter than AlphaCNOT's best of 100.
On IBM's 9-qubit line, FrugalCube at width 4096 gives circuits 4.9 CNOT shorter than IBM's best of 10{,}000 rollouts,
in 5.4 against 36\,s (Table~\ref{tab:cnot9}).
AlphaCNOT does not cover this layout.

\begin{table}[t]
\centering
\caption{CNOT synthesis on four 8-qubit layouts of IBM's models, named as in AlphaCNOT, 200 random matrices each, one
CPU core per method. Mean CNOT count over the 200 matrices, and mean time per circuit, measured with one method
running at a time on the first 20. Every circuit reproduces its matrix exactly. Paired differences on 8-H and 8-T2,
with their 95\,\% confidence intervals, are in Table~\ref{tab:cnotpairs}. $^\ast$FrugalCube's beam guided by a
hand-made measure of the matrix instead of the network (Appendix~\ref{app:cnot}).}
\label{tab:cnot}
\small
\resizebox{\linewidth}{!}{%
\begin{tabular}{@{}llrrrrrrrr@{}}
\toprule
& & \multicolumn{2}{c}{8-H} & \multicolumn{2}{c}{8-T2} & \multicolumn{2}{c}{8-F} & \multicolumn{2}{c}{8-T1} \\
\cmidrule(lr){3-4}\cmidrule(lr){5-6}\cmidrule(lr){7-8}\cmidrule(l){9-10}
Method & Search & CNOT $\downarrow$ & Time (s) & CNOT $\downarrow$ & Time (s) & CNOT $\downarrow$ & Time (s) &
CNOT $\downarrow$ & Time (s) \\
\midrule
IBM RL (PPO), best of & 10 rollouts & 45.11 & 0.02 & 42.83 & 0.01 & 49.57 & 0.02 & 51.60 & 0.02 \\
 & 100 rollouts & 41.57 & 0.17 & 41.05 & 0.13 & 46.19 & 0.14 & 48.11 & 0.15 \\
 & 1{,}000 rollouts & 40.03 & 1.58 & 39.98 & 1.38 & 44.27 & 1.43 & 46.49 & 1.44 \\
 & 10{,}000 rollouts & 38.93 & 14.94 & 39.57 & 13.33 & 43.07 & 13.97 & 45.27 & 14.29 \\
\midrule
AlphaCNOT (MCTS), best of & 1 episode & 41.06 & 0.27 & 41.07 & 0.28 & 45.09 & 0.25 & 47.88 & 0.26 \\
 & 10 episodes & 39.24 & 2.67 & 39.60 & 2.77 & 43.19 & 2.54 & 45.69 & 2.63 \\
 & 100 episodes & 38.48 & 27.10 & 38.84 & 26.54 & 42.27 & 25.06 & 44.81 & 26.17 \\
\midrule
Same beam, no network$^\ast$, width & 1{,}024 & 78.56 & 1.31 & 81.23 & 1.39 & 89.06 & 1.15 & 90.14 & 1.34 \\
 & 4{,}096 & 57.91 & 3.08 & 59.54 & 2.95 & 65.49 & 3.17 & 69.98 & 3.62 \\
 & 16{,}384 & 50.40 & 10.42 & 51.42 & 10.75 & 56.47 & 9.90 & 60.12 & 10.81 \\
\midrule
FrugalCube, width & 64 & 41.60 & 0.14 & 42.10 & 0.11 & 45.20 & 0.10 & 47.28 & 0.09 \\
 & 256 & 39.45 & 0.36 & 40.38 & 0.27 & 42.87 & 0.22 & 44.96 & 0.24 \\
 & 1{,}024 & 38.27 & 0.97 & 38.88 & 0.77 & 41.80 & 0.72 & 43.75 & 0.78 \\
 & 4{,}096 & 37.45 & 2.89 & 38.12 & 2.73 & 41.02 & 2.43 & 42.98 & 2.66 \\
 & 16{,}384 & \textbf{36.84} & 10.30 & \textbf{37.59} & 10.54 & \textbf{40.48} & 9.86 & \textbf{42.48} & 10.42 \\
\bottomrule
\end{tabular}}
\end{table}

\paragraph{Where the gain comes from.}
Without the network, the beam keeps its two roots and its table and scores each child by a hand-made measure of the
matrix (the sum over columns of the $\log_2$ of the column weight).
At width 16{,}384, it then needs 50.4 to 60.1 CNOT on the four 8-qubit layouts, 14 to 18 more than FrugalCube at the
same width and time, and 116 against 62 on the 9-qubit line (Table~\ref{tab:cnot}, Figure~\ref{fig:cnot}).
Given the network, width does most of the work, and the other parts of the search count less than on the cube
(Appendix~\ref{app:cnot}).
From one second on, the policy-value score beats the policy score by 0.1 to 0.5 CNOT at equal time, interpolated on
the curve of the default search (Table~\ref{tab:cnotabl} gives the differences at equal width), and scoring every
child by its own value stays 0.06 to 0.25 CNOT behind it from 1 to 4\,s per circuit, and further behind at shorter
times.
Both heads share the work, the value far from the goal, where the policy is nearly uniform, and the policy near it
(Appendix~\ref{app:cnot}).
The endgame table gains 0.1 to 0.2 CNOT, and the inverse root nothing, unlike on the cube.

\paragraph{The measurements of Section~\ref{sec:analysis} give a different picture.}
Two of the three apply here, while the oracle would need optimal circuits, unknown at these sizes.
As on the cube, a level of the beam holds twice as many matrices as lie at that distance from the identity until the
beam is full, and this count matches the beam level by level on the first 20 test matrices of each layout.
The first cut comes at level 3 at width 1024 and at level 5 at width 16{,}384, for circuits of 37 to 44 CNOTs.
Width thus crosses almost no distance by enumeration, and the network ranks almost every level.
With exact distances up to 16 CNOTs, from a table of radius 9 and a search around each matrix, we find the opposite of
the cube for the labels.
Random walks fold back, and from length 9 to 16 the policy label brings the matrix closer for only 68 to 82\,\% of the
walks, against about 97\,\% on the cube, while the network's top move does so for at least 91\,\% of these states.
Near the goal, the network is therefore better than its labels, and if it limits the search, it does so beyond the
distances that can be checked exactly.
\section{Discussion and conclusion}
\label{sec:conclusion}

With a 3.9M network trained in 100 minutes, a score at one network call per state, one beam over the cube and its
inverse, and an exact table near the goal, we find optimal solutions for 84.1\,\% of the test cubes at a mean of
0.89\,s per cube.
On CNOT synthesis, with a network trained for 45 minutes on a laptop, this search gives shorter circuits than two
learned synthesis methods from about a third of a second per circuit, and without the network it stays far behind
both.

We measured the labels and the network by exact distance to the goal, which suggests why width works.
The labels of random scrambles stay right up to at least 16 moves, but the network learns them reliably only near the
goal.
Beyond about 16 moves, its ranking reaches a plateau shared by the networks of DeepCubeA and CayleyPy.
Changing the size, the data or the targets did not move it in our runs either.
A wide beam crosses this plateau by keeping every state, and starts to choose where the network is still learning,
which is where the optimal path is lost.
Three of the measurements we made apply to any learned beam search on a graph where some exact distances are known.
Counting the states the beam keeps whole gives the level of its first cut, and an oracle that keeps an optimal path
for a given number of levels tells where a better ranking would help.
Checking the training labels against exact distances then tells whether the labels or the network are the limit
there.
On CNOT synthesis, the first and the last give a different picture from the cube's, with a beam that chooses from its
first levels and a network better than its labels near the goal.

\paragraph{Limitations.}
On the cube, the evidence covers one metric and one benchmark, and we trained only the final network and its uniform
control more than once.
We reran only CayleyPy's single network on the same hardware, which leaves the other time comparisons indicative, and
FrugalCube does not reach the 98.4\,\% of CayleyPy's 26-network ensemble.
We observed the plateau for multilayer perceptrons of up to 15.5M parameters on sticker or canonical piece inputs,
including the released networks of DeepCubeA and CayleyPy, and checked the labels against exact distances up to
16 moves only.
Each training pilot ran for at most 30{,}000 steps, on at most about 57{,}000 search labels or 10{,}000 exact
distances, and RL at the scale of the limited-horizon Bellman training of Hadar et al., 10 to 12
GPU-days~\citep{hadar2026lhbl}, remains untested.
On CNOT synthesis, the comparison covers five IBM layouts of 8 and 9 qubits with one training each, its times are
measured on one laptop on 20 matrices per setting, and optimal circuits are not known at these sizes.

\paragraph{Future work.}
Where the beam starts to choose, the labels are right but the network learns them slowly, and inputs made canonical
under the symmetries of the cube did not change this.
An architecture built on the group structure of the cube~\citep{krutsky2025symmetry} is therefore the next test of
whether the representation is part of this limit.
On CNOT synthesis, larger layouts and a goal that accepts any relabelling of the output qubits are the next tests.

\paragraph{Code availability.}
The code, the scripts of every experiment, the CNOT test matrices and the networks' weights are available at
\url{https://github.com/Kiyogen24/FrugalCube}.

\bibliographystyle{plainnat}
\bibliography{refs}

\appendix
\section{Implementation, setup and hyperparameters}
\label{app:hyper}

\paragraph{Implementation.}
States are arrays of 54 sticker colours, and children are produced by a gather with a precomputed permutation table.
States are identified by 64-bit hashes, duplicates are removed by sorting, and seen states and table states are
found by binary search in sorted arrays of hashes.
Every returned solution is checked by applying it to the scrambled cube, so a hash collision could only drop a state
wrongly, never produce a wrong solution.
The network runs in bfloat16.
The search's peak working memory is about 13\,kB per state of the beam, which makes 4.7\,GB at the one-second width
(plus the table) and about 27\,GB at $2^{21}$, so FrugalCube is frugal in parameters and time, but not in working
memory at the largest widths.
Timings are measured on one NVIDIA RTX A6000, thermally throttled during the experiments, from the start of a search
to its checked solution, without loading the network, the table or the cubes.
The mean time per cube includes the first cube of each run, which pays the GPU's warm-up.
The same code runs on a CPU and returns solutions of the same length on all but 2 of 400 cubes checked against the
GPU.

\paragraph{Reuse of the test set and training runs.}
Early design choices, such as $\lambda$ and the roots, were selected on one half of the test set and confirmed on the
other, and later ones were checked on fresh random cubes (one random walk of 199 or 200 moves each), whose solution
lengths are compared without optimal references.
The range of focused lengths was set from training walks, before any search.
With the first training, the one-second solver finds 83.6 and 84.6\,\% optimal solutions on the even and odd test
cubes, and on 1000 fresh
cubes the mean lengths of the search without the table at widths $2^{12}$ to $2^{17.7}$ are within 0.04 moves of those
on the test set.
Only the final network and the uniform network of 90 minutes were trained three times, with seeds 0, 1 and 2, so for
the other configurations $z$ measures the variation over cubes, not over training runs.
Seed 0, the first training, gives every result of the paper (Table~\ref{tab:seeds}), and seeds 1 and 2 were searched
on another A6000 of the same provider.
Over the three seeds, the focused networks give solutions 0.037 moves shorter than the uniform ones (95\,\%
confidence interval $[-0.058, -0.015]$), or 0.43 width doublings, and each focused network beats each uniform one.
Two trainings of the same network give mean lengths within 0.024 moves of each other, a difference that is never
significant, and the mean time of the one-second solver ranges from 0.83 to 0.95\,s at the same width.

\begin{table}[h]
\centering
\caption{Three trainings of the final network (focused lengths) and of the uniform network, 90 minutes each, at one
second per cube on the 1000 test cubes. Table: the one-second solver, width $2^{18.5}$; no table: width $2^{17.7}$.
$\Delta$: paired length difference, focused minus uniform, at the same seed.}
\label{tab:seeds}
\small
\begin{tabular}{@{}lrrrrrrr@{}}
\toprule
& \multicolumn{2}{c}{Focused, table} & \multicolumn{2}{c}{Focused, no table} & \multicolumn{2}{c}{Uniform, no table}
& \\
\cmidrule(lr){2-3}\cmidrule(lr){4-5}\cmidrule(lr){6-7}
Seed & Optimal (\%) & Length & Optimal (\%) & Length & Optimal (\%) & Length & $\Delta$ \\
\midrule
0 & 84.1 & 20.959 & 81.3 & 21.015 & 79.5 & 21.057 & $-0.042$ \\
1 & 85.2 & 20.935 & 80.7 & 21.029 & 79.7 & 21.049 & $-0.020$ \\
2 & 85.0 & 20.941 & 81.6 & 21.009 & 79.2 & 21.057 & $-0.048$ \\
\midrule
mean & 84.8 & 20.945 & 81.2 & 21.018 & 79.5 & 21.054 & $-0.037$ \\
\bottomrule
\end{tabular}
\end{table}

\paragraph{Notes to Table~\ref{tab:main}.}
$^\ast$With T-calibration, a second search pass that doubles the search time by the authors' account; the paper does
not say whether the time includes it.
At width $2^{19}$, the same method reports 81.7\,\% optimal solutions and a mean length of 21.00 in 19.9\,s per cube.
$^\P$98.4\,\% in CayleyPy's table, 97.6\,\% in its text; the table's mean length matches 16 non-optimal cubes.
$^\ddagger$On these 200 cubes, the one-second solver finds solutions shorter by 0.13 moves ($z=-2.2$, 95\,\% interval
$-0.25$ to $-0.01$), and by 0.16 moves on average over the three trainings.
The results released with DeepCubeA's code, as reported by EfficientCube, reach 65.0\,\% optimal solutions and a mean
length of 21.35.
FrugalCube's 3.9M parameters are trained on 8.6B examples for the policy and 0.5B for the value head.

\begin{table}[H]
\centering
\caption{Hyperparameters of the final solver.}
\label{tab:hyper}
\small
\begin{tabular}{@{}ll@{}}
\toprule
Input & one-hot stickers, $54\times6=324$ \\
Network & Linear 324$\to$2000, BN, ReLU; Linear 2000$\to$512, BN, ReLU; 4 residual blocks of width 512 \\
Heads & policy: Linear 512$\to$12; value: MLP 512$\to$256$\to$1 on the frozen trunk \\
Parameters & 3.80M (trunk and policy) + 0.13M (value head) \\
Data & random walks of 26 moves, generated on the GPU; batches of 26{,}000 prefixes \\
Walk rule & no move undoing the previous one, no three identical consecutive moves \\
Focused lengths & prefixes of length 9 to 18 all kept, the others kept with probability 1/4 (policy training) \\
Optimiser & Adam, learning rate $10^{-3}$, constant \\
Policy training & 331{,}721 steps, 8.62B examples, 97 min (1.48M examples/s) \\
Value training & 3 min, 0.50B examples, uniform lengths, MSE to the scramble length \\
Score & $\Vh(s)-\lambda\log\pih(a|s)$, $\lambda=1$ \\
Roots & $s$ and $s^{-1}$ in one beam \\
Search & beam, duplicates and previously seen states removed, depth cap 40, bfloat16 \\
Endgame table & the 86{,}049{,}153 states within 8 moves of the goal: sorted 64-bit hashes and distances, 775\,MB \\
Hardware & NVIDIA RTX A6000 (48\,GB), thermally throttled (SM clock 1410 instead of 2100\,MHz) \\
Laptop & AMD Ryzen 7 7840HS (8 cores, 16 threads) \\
\bottomrule
\end{tabular}
\end{table}

\section{Network size, training time and training lengths}
\label{app:train}

\begin{table}[H]
\centering
\caption{Network size at one second per cube. Each network is trained for 30 minutes on uniform lengths with the
same recipe and searched without the table at the width reachable in 1\,s on the A6000; 1000 test cubes. $\Delta$:
paired length difference to the 14.7M network ($z$).}
\label{tab:size}
\small
\begin{tabular}{@{}lllrrrr@{}}
\toprule
Params & Layers & Examples & Width at 1\,s & Optimal (\%) $\uparrow$ & Length $\downarrow$ & $\Delta$ length ($z$) \\
\midrule
14.7M & 5000--1000, 4 blocks & 0.90G & 93\,184 & 64.8 & 21.361 & -- \\
3.8M & 2000--512, 4 blocks & 2.88G & 206\,848 & 75.6 & 21.135 & $-0.226$ ($-9.3$) \\
0.85M & 1000--256, 2 blocks & 5.15G & 366\,592 & 69.8 & 21.269 & $-0.092$ ($-3.4$) \\
\bottomrule
\end{tabular}
\end{table}

\begin{table}[H]
\centering
\caption{Training time of the 3.8M network on uniform lengths, searched without the table, on the 1000 test cubes
(A6000). $\Delta$: paired length difference between 180 and 90 minutes of training ($z$), and its worth in width
doublings.}
\label{tab:train}
\small
\begin{tabular}{@{}lrrrrr@{}}
\toprule
& \multicolumn{3}{c}{Optimal (\%) $\uparrow$ after} & \multicolumn{2}{c}{180 against 90 min} \\
\cmidrule(lr){2-4}\cmidrule(l){5-6}
Search & 30 min & 90 min & 180 min & $\Delta$ length ($z$) & Doublings \\
\midrule
$2^{16}$ & 62.8 & 68.9 & 70.1 & $-0.032$ ($-1.6$) & 0.16 \\
1\,s ($2^{17.7}$) & 75.6 & 79.5 & 80.4 & $-0.022$ ($-1.2$) & 0.26 \\
\bottomrule
\end{tabular}
\end{table}

\begin{table}[H]
\centering
\caption{Where the training examples go: 3.8M networks on the A6000, searched at one second per cube without the
table, on the 1000 test cubes and 1000 fresh cubes. $\Delta$: paired length difference to the uniform network of the
same block ($z$); doublings: worth of the difference over both sets of cubes. $^\dagger$Same examples as the uniform
90-minute network, in 96 to 97 minutes on slower GPUs. The 180-minute row is compared with the uniform 90-minute one
(n/r: not run). The uniform 30-minute network of this table is a second training of the recipe of
Tables~\ref{tab:size} and~\ref{tab:train}, run on the same GPU as the focused one.}
\label{tab:samples}
\small
\resizebox{\linewidth}{!}{%
\begin{tabular}{@{}llrrrrrr@{}}
\toprule
Training lengths & Training & Examples & Optimal (\%) $\uparrow$ & Length $\downarrow$ & $\Delta$ test ($z$) &
$\Delta$ fresh ($z$) & Doublings \\
\midrule
uniform & 30 min & 2.87G & 75.7 & 21.131 & -- & -- & -- \\
9--18 & 30 min & 2.81G & 78.0 & 21.087 & $-0.044$ ($-2.3$) & $-0.052$ ($-2.2$) & $+0.33$ \\
\midrule
uniform & 90 min & 8.62G & 79.5 & 21.057 & -- & -- & -- \\
9--18 (final network) & 90 min$^\dagger$ & 8.62G & 81.3 & 21.015 & $-0.042$ ($-2.2$) & $-0.012$ ($-0.6$) & $+0.32$ \\
learning-progress curriculum & 90 min$^\dagger$ & 8.62G & 79.5 & 21.055 & $-0.002$ ($-0.1$) & $-0.020$ ($-1.1$) & $+0.13$ \\
uniform & 180 min & 15.6G & 80.4 & 21.035 & $-0.022$ ($-1.2$) & n/r & $+0.26$ \\
\bottomrule
\end{tabular}}
\end{table}

The 3.8M network and an earlier 14.7M policy network with the architecture of EfficientCube, both trained for 30
minutes, have policy-label cross-entropies within 0.006 nats at every scramble length $k\ge12$, although the larger
one saw 2.8 times fewer examples (1.01G).

\section{Full budget curves}
\label{app:budget}

\begin{table}[H]
\centering
\caption{FrugalCube (final network, first training) at every width run, on the A6000 and the 1000 test cubes, without and with the
endgame table. Time per cube: mean (including the first cube, which pays the GPU's warm-up: 3.6 and 3.7\,s instead
of about 1.0 at one second per cube), median and 95th percentile. Excess: mean length minus optimal length.
$^\ast$On the first 300 cubes. The curve without the table is the reference of the width doubling: a mean length
corresponds to the width at which this search reaches it, interpolated in $\log_2$ width and extended linearly
beyond the widths run.}
\label{tab:budget}
\small
\begin{tabular}{@{}lrrrrrrr@{}}
\toprule
& & \multicolumn{3}{c}{Time / cube (s) $\downarrow$} & & & \\
\cmidrule(lr){3-5}
Width & & Mean & Median & 95th pct. & Optimal (\%) $\uparrow$ & Length $\downarrow$ & Excess $\downarrow$ \\
\midrule
\multicolumn{8}{@{}l}{\emph{Without the endgame table}} \\
$2^{10}$ & 1\,024 & 0.20 & 0.19 & 0.23 & 19.6 & 22.885 & 2.248 \\
$2^{12}$ & 4\,096 & 0.19 & 0.18 & 0.23 & 35.4 & 22.141 & 1.504 \\
$2^{14}$ & 16\,384 & 0.18 & 0.18 & 0.22 & 53.9 & 21.617 & 0.980 \\
$2^{16}$ & 65\,536 & 0.37 & 0.37 & 0.40 & 71.7 & 21.217 & 0.580 \\
$2^{17}$ & 131\,072 & 0.65 & 0.65 & 0.72 & 78.7 & 21.071 & 0.434 \\
$2^{17.7}$ & 206\,848 & 0.99 & 0.99 & 1.10 & 81.3 & 21.015 & 0.378 \\
$2^{19}$ & 524\,288 & 2.35 & 2.35 & 2.52 & 86.0 & 20.919 & 0.282 \\
$2^{20}$ & 1\,048\,576 & 4.62 & 4.66 & 5.00 & 91.0$^\ast$ & 20.810$^\ast$ & 0.180$^\ast$ \\
$2^{21}$ & 2\,097\,152 & 9.15 & 9.23 & 10.07 & 92.0$^\ast$ & 20.790$^\ast$ & 0.160$^\ast$ \\
\midrule
\multicolumn{8}{@{}l}{\emph{With the endgame table}} \\
$2^{18.5}$ & 360\,448 & 0.89 & 0.89 & 1.02 & 84.1 & 20.959 & 0.322 \\
$2^{19}$ & 524\,288 & 1.25 & 1.25 & 1.43 & 86.0 & 20.919 & 0.282 \\
$2^{21}$ & 2\,097\,152 & 4.50 & 4.63 & 5.33 & 92.5 & 20.787 & 0.150 \\
\bottomrule
\end{tabular}
\end{table}

\section{Training pilots and curricula}
\label{app:rl}

\begin{table}[H]
\centering
\caption{Pilots of RL and search-derived training, against a control at equal training time. Base: the network
the method starts from (uniform: the 3.8M network trained 90 minutes on uniform lengths). Width: where the search is
evaluated, from the cube and its inverse except for expert iteration (policy score, one root). $\Delta$: paired change
of the mean solution length ($z$), negative is better. Doublings: its worth in width doublings, positive is better.
$^\ast$With a value weight of 1 instead of 0.1, and compared with the uniform network.}
\label{tab:rl}
\small
\begin{tabular}{@{}p{7.2cm}llrr@{}}
\toprule
Method & Base & Width & $\Delta$ length ($z$) & Doublings \\
\midrule
Expert iteration (search $\to$ labels) & 15.5M & $2^{14}$ & $+0.11$ ($+3.8$) & $-0.3$ \\
Value on search labels (expert iteration) & uniform & $2^{10}$ & $+0.04$ ($+0.6$) & $-0.1$ \\
Bellman targets (capped by $k$) & uniform & $2^{10}$ & $-0.02$ ($-0.3$) & $+0.1$ \\
Exact-distance labels & uniform & $2^{10}$ & $+0.17$ ($+2.4$) & $-0.4$ \\
Exact-distance labels, ten times the steps$^\ast$ & uniform & $2^{10}$ & $+0.75$ ($+8.6$) & $-2.0$ \\
Ranking loss at the beam cutoff & uniform & $2^{10}$ & $+0.28$ ($+6.4$) & $-0.8$ \\
\quad second round on its own beam & uniform & $2^{10}$ & $+0.17$ ($+4.1$) & $-0.4$ \\
\bottomrule
\end{tabular}
\end{table}

\paragraph{Pilot details.}
Expert iteration ran on the GPU, from a 15.5M policy network (piece encoding with 480 inputs, canonical under the 48
symmetries) trained for 60 minutes with the self-supervised objective.
Both arms train 30 more minutes, the control on self-supervised examples only, and expert iteration with 8{,}667
examples from the solutions of random scrambles searched at width $2^{12}$ added to each batch of 26{,}000, and both
are evaluated on the 1000 test cubes.
A search label costs about 78{,}000 network evaluations per cube for about 22 labels, and is itself about two moves
longer than optimal.
The other pilots ran on the CPU, from the uniform 3.8M network with its value head, and fine-tune the whole network
for 3000 steps (learning rate $3\cdot10^{-4}$, cosine) on self-supervised batches of $200\times26$ examples plus the
labelled ones, with the loss policy cross-entropy $+\,0.1\times$ value MSE.
Search labels come from 3065 searches of width $2^{11}$ started from random walks of 12 to 26 moves (56{,}800 labels),
Bellman targets are $1+\min_a\Vh(s\cdot a)$ capped by the scramble length, and exact labels are the distances of the
prefixes of the optimal solutions of the even-numbered test cubes.
The ten-times arm runs 30{,}000 steps with a value weight of 1, and part of its loss comes from the new scale of the
value, for which $\lambda=1$ was not set again.
The value-target arms are evaluated on the odd-numbered test cubes, by the AUC between distances $d$ and $d+2$ on
their prefixes and by a search at width $2^{10}$ from the cube and its inverse on 300 of them, paired with the
control.
For the ranking loss, a teacher of width $2^{14}$ solves 800 fresh cubes for training and 200 for held-out pairs, and
its path is forced to stay in a beam of width $2^{10}$.
At every level where this beam cuts, the child on the path is paired with 8 children from the lower half of the kept
ones (14{,}972 levels), and the loss $\mathrm{softplus}(c_\mathrm{path}-c_\mathrm{other})$ on the costs of
Eq.~\eqref{eq:score} is added with weight 1 to the self-supervised loss.
Its second round collects pairs along the beam of the trained network and trains 3000 more steps on both sets.

\paragraph{Learning-progress curriculum.}
\label{app:curriculum}
The curriculum sets one keep probability per length, in place of the fixed ones of Section~\ref{sec:training}.
Every 3700 steps (about 90 decisions over the run), it measures in evaluation mode the accuracy of the network's
policy on the policy label, on a fixed probe of 100{,}000 scrambles per length drawn once by the training rule.
For each length, the progress is the absolute slope of a least-squares line through the last 8 measurements,
smoothed across neighbouring lengths with weights $(1/4, 1/2, 1/4)$.
With $r$ the mean of the 8 largest progresses, the target keep probability of a length of progress $p$ is
$1/4+3/4\cdot\min(1,p/r)$, and the keep probability moves halfway to its target at each decision.
This accuracy is the reward because, at lengths 12 to 18, it orders eight laptop networks trained with fixed choices
of lengths almost exactly as their search does (rank correlation $-0.93$), whereas their loss at lengths 20 to 26
orders them the wrong way.

\section{Diagnostics and counting arguments}
\label{app:gates}

\paragraph{One step of lookahead.}
On 200 fresh cubes, with the uniform network searched from the cube and its inverse at width $2^{10}$ on the CPU,
scoring each child by $\Vh(s\cdot a)-0.5\log\pih(a|s)$ shortens the solutions by 0.44 moves, for 12.7 times the
evaluations of the default search.
Doubling the width shortens them by 0.29 moves for 2.0 times the evaluations, and quadrupling it by 0.73 moves for
3.7 times, while the child value alone lengthens them by 0.28 moves.
A Q-head added to the trunk and distilled to predict $\Vh(s\cdot a)-\Vh(s)$ for the twelve moves from one call on $s$,
then scored as $Q(s,a)-0.5\log\pih(a|s)$, changes the mean length by $-0.01$ moves, and by $-0.03$ when the whole
network is fine-tuned with it, neither significant.

\paragraph{Improving moves by distance.}
Counting the edges between consecutive distance spheres $S_d$ gives $|S_d|\,b^-(d)=|S_{d-1}|\,b^+(d-1)$, where
$b^-(d)$ and $b^+(d)$ are the mean numbers of moves that decrease and increase the distance at distance $d$.
Every state at distance $d-1\ge1$ has at least one improving move, so $b^+(d-1)\le11$, and a state at distance $d$
has on average at most $11\,|S_{d-1}|/|S_d|$ improving moves.
With the exact sphere sizes of the QTM~\citep{rokicki2014qtm}, this bound is 1.18, 1.19 and 1.21 at distances 16, 17
and 18, and with the published estimates of the next spheres it is about 1.3 at distance 19 and 2.4 at distance 20.

\paragraph{Labels of random scrambles.}
Table~\ref{tab:labels} uses 400 scrambles of 16 moves drawn by the training rule.
The exact distance of each prefix follows from that of the previous one.
Each move changes the distance by one, and the move brought the cube closer if and only if a state within $d-1-7$
moves of the new state belongs to an exact table of the 9.2M states within 7 moves of the goal, where $d$ is the
distance before the move.

\paragraph{Beam boundary and oracle.}
In the beam-boundary diagnostic, the teacher's solution is transposed into each root (reversed and inverted for
$s^{-1}$), and the rank of the path at a depth is the number of distinct candidates with a strictly lower cost than
the best state of the path at that depth.
In the oracle of Section~\ref{sec:gateb}, the path is the optimal solution of the test set (whose published scramble
is its inverse), followed from the root $s$; at each depth $t\le T$ where the beam does not keep the path's state,
that state takes the place of the last kept one, or a free slot if the level is not full.
On its way down, the path has to be added back about six times at width $2^{10}$, and kept until about 7 moves from
the goal, it yields an optimal solution for 99.7\,\% of the cubes.

\section{CNOT synthesis: setup and ablation}
\label{app:cnot}

\paragraph{Instances and baselines.}
For each layout, the 200 test matrices are drawn uniformly among the invertible matrices over $\mathrm{GF}(2)$, with a
fixed seed.
IBM's models are the local linear-function models of the package qiskit-ibm-transpiler (version 0.18), whose layouts
8qJ, 8qT2, 8qF, 8qT1 and 9qL are AlphaCNOT's 8-H, 8-T2, 8-F and 8-T1, and a 9-qubit line.
The qubit numbers differ on 8-F and 8-T1, so AlphaCNOT runs on relabelled matrices and its circuits are mapped back.
IBM's models run with their own synthesis, which samples $k$ rollouts from the policy and keeps the shortest.
AlphaCNOT runs its released exact-identity checkpoints for each 8-qubit layout, with the inference settings stored in them
(50 simulations per move, at most $4n^2$ moves), as the best of $k$ episodes with different seeds.
Its permutation-relaxed checkpoints, which stop at any permutation matrix, solve a different problem and are not
compared.
It runs as in its released inference code, one move at a time with a compiled tree search per move, and its $k$
episodes one after another.

\paragraph{Timing.}
Every method runs in its own single-threaded process, and the time of a circuit is its wall-clock synthesis time,
after the model is loaded and compiled.
The CNOT counts come from runs on all 200 matrices, made with two to ten such processes in parallel on the laptop,
an 8-core AMD Ryzen 7 7840HS.
All the times reported here come from a separate run of the first 20 matrices of each layout, one process at
a time, with nothing else running and the laptop on mains power.
The counts do not depend on the load.
FrugalCube's beam and AlphaCNOT's seeded searches are deterministic and give the same CNOT count on each of these 20
matrices in both runs, while IBM's rollouts are sampled anew but their number is fixed.
On 8-H and 8-T2, a second pass over the main settings, in reverse order, gives times within 11\,\% of the first for
IBM and AlphaCNOT
and within 26\,\% for FrugalCube, faster on one layout and slower on another.
\paragraph{Paired differences.}
Table~\ref{tab:cnotpairs} compares FrugalCube with the other methods matrix by matrix, on the same 200 matrices.
The interval is the mean difference plus or minus 1.96 standard errors.

\begin{table}[H]
\centering
\caption{Paired CNOT difference between FrugalCube at a given width and another method, on the same 200 matrices per
layout (negative when FrugalCube is shorter), with its 95\,\% confidence interval. The time of each setting is in
Table~\ref{tab:cnot}.}
\label{tab:cnotpairs}
\small
\begin{tabular}{@{}rlrrrr@{}}
\toprule
& & \multicolumn{2}{c}{8-H} & \multicolumn{2}{c}{8-T2} \\
\cmidrule(lr){3-4}\cmidrule(l){5-6}
Width & Compared with & $\Delta$ & 95\,\% CI & $\Delta$ & 95\,\% CI \\
\midrule
64 & IBM RL, best of 100 rollouts & $+0.04$ & $[-0.38, +0.45]$ & $+1.04$ & $[+0.69, +1.40]$ \\
256 & AlphaCNOT, best of 1 episode & $-1.61$ & $[-1.96, -1.26]$ & $-0.69$ & $[-1.03, -0.36]$ \\
256 & IBM RL, best of 1{,}000 rollouts & $-0.57$ & $[-0.86, -0.29]$ & $+0.39$ & $[+0.09, +0.69]$ \\
1{,}024 & AlphaCNOT, best of 10 episodes & $-0.97$ & $[-1.22, -0.73]$ & $-0.71$ & $[-0.95, -0.48]$ \\
1{,}024 & AlphaCNOT, best of 100 episodes & $-0.21$ & $[-0.41, -0.01]$ & $+0.04$ & $[-0.15, +0.23]$ \\
1{,}024 & IBM RL, best of 10{,}000 rollouts & $-0.67$ & $[-0.87, -0.46]$ & $-0.69$ & $[-0.90, -0.47]$ \\
4{,}096 & AlphaCNOT, best of 10 episodes & $-1.78$ & $[-2.03, -1.54]$ & $-1.49$ & $[-1.70, -1.27]$ \\
16{,}384 & AlphaCNOT, best of 100 episodes & $-1.64$ & $[-1.83, -1.44]$ & $-1.25$ & $[-1.41, -1.09]$ \\
16{,}384 & IBM RL, best of 10{,}000 rollouts & $-2.09$ & $[-2.30, -1.88]$ & $-1.98$ & $[-2.16, -1.79]$ \\
\bottomrule
\end{tabular}
\end{table}

\paragraph{FrugalCube on CNOT.}
The network is a residual MLP with one hidden layer of 256 units and one residual block of width 256 (219{,}919
parameters).
It is trained on random walks of 300 CNOTs in which no move repeats the previous one, 32 walks per step, with Adam
(learning rate $10^{-3}$, cosine decay) and the value in units of 45 moves, for 45 minutes on 3 threads.
$\lambda$ is chosen among 0.5 to 64 on 50 random matrices at width 64, and the endgame table stops at the last full
level under 2M states (radius 7, and 8 on 8-T1).
Every circuit of FrugalCube and IBM is checked by Qiskit (the matrix realised, only allowed gates, the CNOT count),
9{,}600 of FrugalCube's on the 8-qubit layouts, and every AlphaCNOT circuit is replayed to the identity.

\paragraph{The beam without learning.}
The baseline keeps FrugalCube's beam, its two roots and its endgame table, and scores every child by a measure of its
matrix instead of the network.
Three measures were tried, the number of ones minus $n$, the sum over columns of $\log_2$ of the column weight, and
the same sum over rows and columns, and the column sum gave the shortest circuits on the 50 validation matrices of
every layout.
It needs no training, and its times are measured as those of the other methods.
On the 9-qubit line at width 1024, it finds no solution within 300 levels for 101 of the 200 matrices.

\begin{table}[tbp]
\centering
\caption{Ablation of FrugalCube on CNOT synthesis, 200 matrices per layout, one core. $\Delta$: paired CNOT difference
to the default search at the same width ($z$), except for the value of every child, compared with the default at four
times its width, which is 1.2 to 1.6 times faster. At equal time, interpolated on the curve of the default search, the
value of every child is 0.07 to 0.25 CNOT longer in these two rows, and 0.06 and 0.19 at width 512, not shown.}
\label{tab:cnotabl}
\small
\resizebox{\linewidth}{!}{%
\begin{tabular}{@{}lrrrrrrr@{}}
\toprule
& & \multicolumn{3}{c}{8-H} & \multicolumn{3}{c}{8-T2} \\
\cmidrule(lr){3-5}\cmidrule(l){6-8}
Search & Width & CNOT $\downarrow$ & $\Delta$ ($z$) & Time (s) & CNOT $\downarrow$ & $\Delta$ ($z$) & Time (s) \\
\midrule
Default: $\Vh(s)-\lambda\log\pih(a|s)$, two roots, table & 1{,}024 & 38.27 & -- & 0.97 & 38.88 & -- & 0.77 \\
 & 4{,}096 & 37.45 & -- & 2.89 & 38.12 & -- & 2.73 \\
No endgame table & 1{,}024 & 38.46 & $+0.20$ ($+6.0$) & 0.87 & 39.04 & $+0.15$ ($+5.0$) & 0.78 \\
 & 4{,}096 & 37.60 & $+0.15$ ($+5.7$) & 3.10 & 38.23 & $+0.12$ ($+4.9$) & 2.75 \\
One root & 1{,}024 & 38.27 & $+0.00$ ($+0.0$) & 0.93 & 38.90 & $+0.01$ ($+0.1$) & 0.74 \\
 & 4{,}096 & 37.54 & $+0.09$ ($+1.3$) & 3.09 & 38.13 & $+0.02$ ($+0.3$) & 2.50 \\
One root, no table & 1{,}024 & 38.45 & $+0.18$ ($+2.0$) & 0.85 & 39.07 & $+0.18$ ($+1.9$) & 0.75 \\
 & 4{,}096 & 37.67 & $+0.21$ ($+3.1$) & 3.04 & 38.24 & $+0.13$ ($+1.8$) & 2.67 \\
Policy score (path $-\log\pih$) & 1{,}024 & 38.52 & $+0.26$ ($+2.9$) & 0.87 & 39.45 & $+0.56$ ($+5.1$) & 0.76 \\
 & 4{,}096 & 37.80 & $+0.35$ ($+5.2$) & 2.89 & 38.60 & $+0.48$ ($+6.2$) & 2.60 \\
Value of every child (14 calls per state) & 256 & 38.28 & $+0.02$ ($+0.2$) & 1.15 & 38.90 & $+0.01$ ($+0.2$) & 1.14 \\
 & 1{,}024 & 37.33 & $-0.12$ ($-2.0$) & 4.35 & 38.07 & $-0.04$ ($-0.8$) & 4.29 \\
\bottomrule
\end{tabular}}
\end{table}

\paragraph{The two heads in the beam.}
In a beam of width 1024 from one root without the table, on 20 matrices, the policy term alone would keep 48 to 55\,\%
of the states the beam keeps in the first five levels, and the value term alone 75 to 85\,\%; in levels 26 to 30,
these shares become 90 to 94\,\% and 23 to 28\,\%.

\paragraph{The 9-qubit line.}
On IBM's 9-qubit line, the network has the same architecture, with 224{,}785 parameters, and is trained in the same
way, but on walks of 400 CNOTs and with the value in units of 67 moves, which gives 72M examples in 45 minutes.
$\lambda$ is 32, and the endgame table holds the 667{,}040 matrices within 7 CNOTs of the identity.
At widths 256 and 1024, the beam finds no solution within 300 levels for two and one of the 200 matrices
(Table~\ref{tab:cnot9}).
Every circuit it finds, 1{,}163 over all the widths tried, is checked by Qiskit.

\begin{table}[H]
\centering
\caption{CNOT synthesis on IBM's 9-qubit line, 200 random matrices, one CPU core per method. Solved: matrices for
which a circuit is found. CNOT: mean over the solved matrices. Time: mean over all attempts on the first
20 matrices, with one method running at a time. The beam without a network solved 6 and 19 of these matrices
at widths 1024 and 4096, respectively. $\Delta$: paired CNOT difference to IBM's best
of 10{,}000 rollouts on the matrices both solve, with its 95\,\% confidence interval.}
\label{tab:cnot9}
\small
\begin{tabular}{@{}llrrrrr@{}}
\toprule
Method & Search & Solved & CNOT $\downarrow$ & Time (s) & $\Delta$ & 95\,\% CI \\
\midrule
IBM RL (PPO), best of & 100 rollouts & 200 & 74.69 & 0.34 & $+6.12$ & $[+5.69, +6.55]$ \\
 & 1{,}000 rollouts & 200 & 71.00 & 3.36 & $+2.42$ & $[+2.04, +2.80]$ \\
 & 10{,}000 rollouts & 200 & 68.58 & 35.90 & -- & -- \\
\midrule
Same beam, no network, width & 1{,}024 & 99 & 196.72 & 8.39 & $+128.52$ & $[+115.70, +141.33]$ \\
 & 4{,}096 & 193 & 171.81 & 19.70 & $+103.34$ & $[+95.14, +111.53]$ \\
 & 16{,}384 & 200 & 115.58 & 42.39 & $+47.01$ & $[+43.52, +50.49]$ \\
\midrule
FrugalCube, width & 256 & 198 & 72.30 & 0.61 & $+3.76$ & $[+2.39, +5.13]$ \\
 & 1{,}024 & 199 & 66.75 & 1.70 & $-1.86$ & $[-2.44, -1.28]$ \\
 & 4{,}096 & 200 & 63.71 & 5.42 & $-4.87$ & $[-5.30, -4.43]$ \\
 & 16{,}384 & 200 & \textbf{62.18} & 23.24 & $-6.39$ & $[-6.82, -5.97]$ \\
\bottomrule
\end{tabular}
\end{table}

\end{document}